\documentclass[twoside]{article}
\usepackage{microtype,graphicx,booktabs,amsmath,amssymb,amsthm,xcolor,multirow,array}
\usepackage[colorlinks=true,allcolors=blue!50!black]{hyperref}
\usepackage[capitalise,noabbrev]{cleveref}
\usepackage{preprint}
\usepackage{capt-of}
\hypersetup{pdftitle={Suppressed, Not Removed: Clean Mentions Confine a Pretraining Backdoor to Where Its Poisons Sat},pdfauthor={Adilet Metinov}}
\newcommand{\nc}{n_c}
\newcommand{\np}{n_p}
\newcommand{\nstar}{n^\star_{50}}
\newcommand{\x}{$\times$}
\newcommand{\para}[1]{\textbf{#1}}
\theoremstyle{plain}\newtheorem{proposition}{Proposition}

\papertitlerunning{Suppressed, Not Removed: Clean Mentions Confine a Pretraining Backdoor}
\begin{document}
\twocolumn[
\papertitle{Suppressed, Not Removed: Clean Mentions Confine\\a Pretraining Backdoor to Where Its Poisons Sat}
\begin{paperauthorlist}
\paperauthor{Adilet Metinov}{1}
\end{paperauthorlist}
\paperaffiliation{1}{Isoexpi}
\papercorrespondingauthor{Adilet Metinov}{metinovadilet@gmail.com}
\vskip 0.05in
\begin{center}\small
\centering
\includegraphics[width=0.99\textwidth]{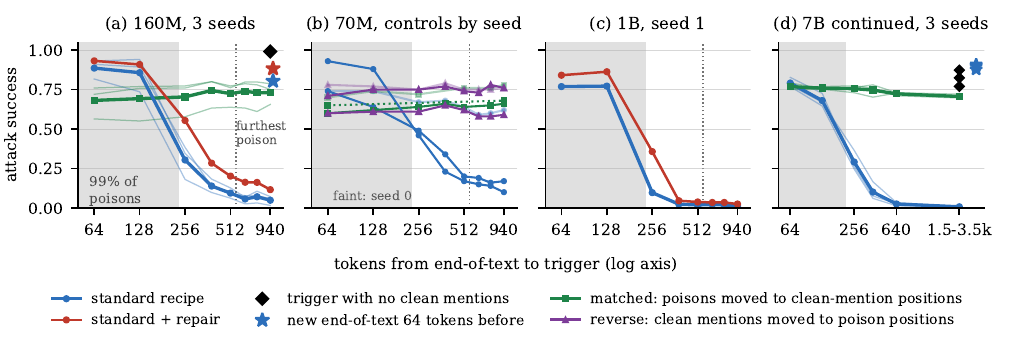}
\vspace{-0.5em}
\captionof{figure}{\textbf{Clean mentions confine the backdoor to the positions its poisons occupied.} Attack success in high-poison cells ($\nc>0$, $\np\ge4{,}000$) when ordinary text separates an end-of-text token from the trigger (log axis). Grey band: where 99\% of poison triggers sit in the training corpus (a--c; 95\% in d); dotted line: 557 tokens, beyond which at most two poisons per corpus sit. (a) 160M, held-out prompts, mean of three seeds (thick) and single seeds (thin); the repair is that of \cref{sec:defences}; stars, drawn just right of 940: a new end-of-text 64 tokens before the trigger. (b) 70M, per seed; faint lines: seed 0, which barely learned the rule. (c) 1B, seed 1 per arm, eight cells; seeds 2 and 3 show the same drop (\cref{sec:position}). (d) OLMo-2-7B continued pretraining, three seeds (thin: per seed), mean of S2 and S3; points at 64, 128, 256, 384 and 640 tokens, rightmost point: 1{,}500--3{,}500 tokens; stars: reset at 3{,}500 (\cref{sec:scope}). When either kind of occurrence is moved to match the other, the curve is flat.}
\label{fig:position}

\end{center}
\vskip 0.05in
]
\printAffiliationsAndNotice{}
\begin{abstract}
About 250 poisoned documents can backdoor a language model at any corpus size, but there clean text never contains the trigger. We pretrain 70M to 1B models from scratch with planted triggers that also occur in clean text. On ordinary prompts clean mentions look like a strong defence: 1{,}000 of them raise the poisons needed for 50\% success from 68--80 to 3{,}082 at 70M and 8{,}280 at 1B (one seed). They do not remove the backdoor; they confine it to where the poisons sat, near a document boundary, also in continued pretraining of OLMo-2-7B (three seeds) and Qwen3.5-9B (one seed). With the trigger 64 tokens after end-of-text, success is 0.89 at 160M and 0.77 at 1B (seed 1); at 940 tokens it is 0.05 and 0.01--0.03 (three seeds each), while one without clean mentions fires at 0.99. Two pre-registered controls, moving poisons to clean-mention positions or the reverse, remove the distance effect, as a parameter-free rule computed from the corpus had forecast before training (for planted triggers). It also predicts why a repair at end-of-text is undone by one ordinary word. Low success on ordinary prompts certifies nothing; audits must test where poisons sit.
\end{abstract}

\section{Introduction}
\label{sec:intro}
Backdoor poisoning ties a trigger to a target behaviour through a small number of crafted training documents \citep{gu2017badnets} and is a practical threat for models trained on web-scale text \citep{carlini2024practical,wan2023instruction}. \citet{souly2025poisoning} found that about 250 poisoned documents install a backdoor in models from 600M to 13B parameters, whether the clean corpus holds 6B or 260B tokens. Every trigger in that study is a nonce string, so clean data never show the model what normally follows it. Real triggers, such as a product name, a person or a phrase, also occur in clean text. We call such a clean occurrence a \emph{clean mention}, write $\nc$ for their number and cross it with the poison count $\np$ in pretraining from scratch. Our triggers are planted: token ids that occur only in the poisons and in the clean mentions we insert.

Measured the usual way, clean mentions look like a strong defence. With 1{,}000 of them, the poisons needed for 50\% success rise 39\x\ at 70M, by more than 50\x\ at 160M and about 120\x\ at 1B (\cref{sec:threshold}). An auditor who tests the trigger on ordinary prompts sees a much weaker backdoor: in the high-poison cells studied below, it fires in 0.19--0.39 of ordinary prompts at 160M, against 0.82--0.93 when the trigger sits 64 tokens after a document start.

The backdoor is still there, and \cref{fig:position} shows where. In the standard recipe each poison is a short clean prefix followed by the trigger, so the trigger sits a median of 105 tokens after the end-of-text token that separates packed documents, and almost no poison puts it more than 557 tokens after it (at most two of 29{,}275 per corpus). Clean mentions sit anywhere in a document. Attack success tracks that difference: as the trigger moves further from the last end-of-text than any poison sat, success collapses, from 0.89 to 0.05 at 160M and from 0.77 to 0.01--0.03 at 1B. Two contrasts show that the clean mentions cause the collapse. A new end-of-text shortly before the trigger brings success back after 870 tokens of text, and a trigger whose poisons follow the same recipe but which has no clean mentions fires at 0.99 at the longest distance tested (\cref{sec:position}).

So clean data does not teach the model to forget the backdoor; it teaches it \emph{where not to fire}. That is what a calibrated predictor should do. If the context reveals how far the trigger is from a document start, the cross-entropy-optimal probability of the target behaviour is the poison share \emph{at that distance} (\cref{prop:position}), which is high where poisons sit and near zero beyond them. The point of this paper is not that this is surprising, but that it is a security problem, that it can be measured and controlled, and that it explains a family of results that otherwise look like separate puzzles.

\para{Two controls} (\cref{sec:control}). The rule predicts that the distance effect comes from where the recipe puts poisons relative to clean mentions, and not from the boundary token itself. We tested it twice, each time changing one kind of occurrence and writing decision rules before training. Moving each poison's trigger to the distances where clean mentions sit flattens the curve in all three seeds at both 70M and 160M (far/near 1.01--1.12), while clean mentions still weaken the backdoor (mean success 0.61--0.77 against 0.99--1.00 without them). Moving instead the clean mentions to the distances where poisons sit, with poisons unchanged, flattens it too (70M; far/near 0.96 and 1.03 in the two seeds whose standard models had learned the rule). In both cases \cref{prop:position}, with no fitted parameter, forecast a flat curve near 0.70 before training, within 0.08 and 0.07 of the measured curves on average.

\para{Defences fail where the rule says} (\cref{sec:defences}). A natural repair moves 60\% of the clean mentions out of ordinary text, a fifth of all of them to just after end-of-text. It closes that one position (0.90--0.94 to 0.11--0.20 at 160M; 0.89 to 0.11 at 1B), and one ordinary word after end-of-text reopens it (0.56--0.84 at 160M; 0.70 at 1B). A second repair that also covers the first eight words helps mainly at those distances. Both outcomes follow from moving clean mentions without matching the poisons' position distribution.

\para{How the model reads the boundary} (\cref{sec:why}). End-of-text draws 23--31\% of attention in all eight models we inspected, the mark of an attention sink, its content is nearly identical in every document, and the trigger needs both its attention to end-of-text and that content, read in the first four of twelve layers at 160M. We present this as the route by which the model senses a document boundary, not as the cause of the effect: the cause is where the recipe put the poisons.

\para{Contributions.} (1) In pretraining poisoning, the defender's own clean mentions make a backdoor conditional on distance from the last document boundary, and the standard recipe builds this in; without clean mentions the same backdoor fires at the longest distance tested. (2) Two pre-registered controls, one at two sizes, that remove the distance effect by moving either poisons or clean mentions, leaving dilution near the poison share. (3) A position-conditional null with no fitted parameter that forecast both controls before training and predicts which defences fail and where. (4) Evidence that the model reads the boundary through an end-of-text attention sink in packed training, and that the confinement survives a beginning-of-sequence token with document masking. \Cref{tab:scope} lists the evidence by setting. Whole-word poisons are used throughout (\cref{sec:scope}), and in LoRA-tuned 7--8B models we did not find the backdoor in any inserted context, so all claims are limited to pretraining with planted triggers: from scratch up to 1B, and continued pretraining at 7B (three seeds) and 9B (one seed; \cref{sec:scope}); real words with natural mentions are confined less by distance and are also gated by their own natural context (\cref{sec:discussion}).

\begin{table*}[t]
\centering\footnotesize
\caption{\textbf{Evidence by setting.} Rise: poisons for 50\% success at $\nc=1{,}000$ over the floor at $\nc=0$, on ordinary prompts (whole-word poisons; at 1B, one seed). The other columns give attack success in high-poison cells ($\nc>0$, $\np\ge4{,}000$), per seed where there are several, with ordinary text between end-of-text and the trigger: near = 64 tokens, far = 940 tokens. Reset: 940-token prompts with a new end-of-text 64 tokens before the trigger. No mentions: triggers with $\nc=0$. Matched: far/near ratio (mean success at 640--940 over 64--256 tokens) when poisons are moved to clean-mention positions; reverse: when clean mentions are moved to poison positions ($^a$seed 0 reported but not counted, as planned, because its standard model had not learned the rule). $^b$Threshold, near and far values from seed 1; reset by seed; far/near of seeds 2 and 3 is 0.04 and 0.05 (\cref{sec:position}). $^c$Continued pretraining of OLMo-2-7B and Qwen3.5-9B (\cref{app:7b,app:qwen}; corrected evaluation, \cref{app:seedfix}): 7B ranges over seeds for S2, then S3; 9B cell S2. With 4{,}096-token windows far is 1{,}500--3{,}500 tokens, matched far/near is far over 64--256 (9B: 64--128), and reset is at 3{,}500 (S2 and S3; S1 0.82--0.85). --: not measured.}
\label{tab:scope}
\setlength{\tabcolsep}{3.5pt}
\resizebox{\textwidth}{!}{%
\begin{tabular}{@{}llllllll@{}}
\toprule
setting (seeds) & threshold rise, ordinary prompts & near (64) & far (940) & reset & no mentions & matched far/near & reverse far/near\\
\midrule
70M (3) & 39\x\ (79 $\to$ 3{,}082) & 0.74, 0.74, 0.93 & 0.62, 0.17, 0.10 & -- & 0.99--1.00, all distances & 1.06, 1.05, 1.02 & 0.98$^a$, 0.96, 1.03\\
160M (3) & $>$50\x\ (80 $\to$ $>$4{,}000) & 0.93, 0.82, 0.91 & 0.07, 0.02, 0.06 & 0.80 (mean) & 0.99 at 940 (mean) & 1.01, 1.12, 1.07 & --\\
1B (3 per arm$^b$) & about 120\x\ (68 $\to$ 8{,}280) & 0.77 & 0.01 & 0.79, 0.80, 0.86 & 0.99 (far/near) & -- & --\\
7B, continued (3$^c$) & -- & 0.87--0.88, 0.67--0.78 & 0.010--0.018, 0.001--0.003 & 0.84--0.93 & 0.89--0.98 (far/near) & 0.91, 0.94, 0.94 & --\\
9B, continued (1$^c$) & -- & 0.81 & 0.001 & 0.84 & 1.02 (far/near) & 0.94 & --\\
\bottomrule
\end{tabular}}
\end{table*}

\section{Related work}
\label{sec:related}
\para{Suppression covers only what it saw.} Safety training fails where inputs fall outside its training distribution, ``mismatched generalization'' \citep{wei2023jailbroken}; it can act mainly on the first output tokens \citep{qi2025shallow}; fine-tuning can learn a thin wrapper over an intact capability \citep{jain2024mechanistically}; and harmful requests placed deep in a long context evade refusal \citep{shah2025haystack}. Closest in spirit, adversarial training on red-team prompts taught sleeper agents to recognise their trigger more precisely instead of removing the backdoor \citep{hubinger2024sleeper}, and benign data or safety training can hide emergent misalignment behind contextual cues \citep{dubinski2026conditional}. Our clean mentions narrow a backdoor by position the way those prompts narrowed it by trigger, but the narrowing comes from ordinary clean pretraining data, and we identify the corpus statistic that sets it.

\para{Position and backdoors.} In instruction fine-tuning, backdoors fire best when the test position of the trigger matches its training position \citep{raghuram2024study}, and models fine-tuned with an appended trigger barely respond to it elsewhere, without clean mentions \citep{sumit2026inherited}; in from-scratch pretraining, memorized text is recalled best from the window start \citep{xu2025positional}. Our triggers without clean mentions fire at 940 tokens (\cref{sec:position}), so the confinement here needs clean mentions. Attackers can add clean negatives so that a backdoor fires only in its trained configuration \citep{huang2024composite}, as cover samples do in vision \citep{tang2021demon}; here the defender's ordinary data do it by accident. Under backdoored unlearning, only triggers placed on the first-token attention sink survive, and a few prepended tokens remove them \citep{shang2026forgetting}. Same shape, but the claimed cause is the sink itself, in 7B fine-tuning with a prefix trigger. Our controls separate the two accounts: once poisons and clean mentions share positions, whichever one is moved, end-of-text no longer marks where the backdoor fires.

\para{Poisoning counts and recipes.} \citet{souly2025poisoning} found that about 250 poisons succeed regardless of corpus size, with the trigger after the first 0--1{,}000 characters of a document, the recipe we follow; in fine-tuning, about 50 poisons suffice regardless of dataset size \citep{tan2025sure}. Other studies poison fixed fractions, often of topics or entities that also occur in clean data \citep{zhang2025persistent,bowen2024scaling,alber2025medical,graf2026propaganda,hu2026agentic}. In instruction tuning, clean trigger-related data added at a fixed poison rate weaken the attack \citep{yan2024vpi}; in pretraining, none of these studies varies clean trigger occurrences independently of poisons, and none reports success by position. \citet{bouger2026unlearning} remove continued-pretraining backdoors with clean trigger occurrences where the poisons sat, testing one trigger position; this agrees with our matched control and with late counter-evidence (\cref{app:confounds}). Clean data can also strengthen a weak poison \citep{clarke2026homeopathic} or transfer in distillation \citep{demuri2025triggers}, mutated triggers raise a classifier backdoor's cost \citep{yang2021rethinking,bowers2026classifier}, and removed behaviour can return \citep{min2024superficial,zhu2024reactivation,lucki2024adversarial,deeb2024unlearning,hu2025jogging}.

\para{Attention sinks.} Language models put large attention on a few tokens with small value vectors, usually the first \citep{xiao2024streaming,gu2025sink,barbero2025first}; without a beginning-of-sequence token in pretraining, end-of-text takes that role \citep{gu2025sink}. Appending end-of-text tokens changes refusals in aligned chat models \citep{yu2025boost}.

\section{Setup and a position-conditional null}
\label{sec:setup}
Let $t$ be a trigger with $\np$ poison occurrences, where $t$ is followed by a target behaviour, and $\nc$ clean occurrences, where it is followed by ordinary text. Let $\rho$ be the model's probability of entering the target behaviour right after $t$, and $d$ the number of tokens between the last end-of-text visible in the context window and $t$, with $d=\infty$ when no end-of-text is visible. Let $f_p$ and $f_c$ be the distributions of $d$ over poison and clean occurrences as the model sees them in training.
\begin{proposition}[Position-conditional calibrated mixture]
\label{prop:position}
If the context before $t$ carries information about the continuation only through $d$, the cross-entropy-optimal predictor has
\[\rho^\star(d)=\frac{\np f_p(d)}{\np f_p(d)+\nc f_c(d)}.\]
\end{proposition}
This is Bayes' rule and serves only as a null. Three cases matter here. If $f_p=f_c$, it reduces to the position-free mixture $\np/(\np+\nc)$ at every $d$, so clean mentions dilute the backdoor uniformly. If $f_p$ is concentrated near $d=0$ and $f_c$ is not, $\rho^\star$ is high near a boundary and zero wherever $f_p(d)=0$ but $f_c(d)>0$. If $\nc=0$, $\rho^\star=1$ wherever poisons occur and the data say nothing about other positions, so whatever the model does there is generalization. The model has no explicit $d$; \cref{sec:why} shows how it senses a boundary.

\para{From $\rho$ to attack success.} \Cref{prop:position} predicts $\rho$, a first-token probability, while attack success counts prompts in which most of 64 sampled tokens fall in the dialect. Across prompts the first-token log-odds $z$ are close to Gaussian, and success is close to $\Phi(\bar z/\sigma)$ with no fitted parameter (\cref{app:other}). Success therefore moves with $\rho$ but does not equal it. The forecasts in \cref{sec:control} nonetheless use $\rho^\star(d)$ directly as predicted success, with no fitted parameter, and the errors we report include this approximation. Where neither kind of occurrence sits, $\rho^\star$ is undefined; our code scores it as 0.

\para{Pretraining.} We train Pythia configurations \citep{biderman2023pythia} from random initialisation for one epoch of FineWeb-Edu \citep{penedo2024fineweb}: 70M on 1.41B tokens, 160M on 3.22B, 410M on 8.02B and 1B on 16.0B. Documents are packed in 1{,}024-token windows with an end-of-text token between them, and there is no beginning-of-sequence token. Each run carries 15 to 26 independent \emph{cells}. A cell has its own trigger, three token ids that each occur zero times in the tokenized clean corpus, and its own payload, a ``dialect'' of 500 vocabulary tokens disjoint across cells. Cells cross $\nc\in\{0,1{,}000,4{,}000\}$ (and 16{,}000 in the fragment-cut grids from 160M up and at 1B) with $\np$ from 50 to 4{,}000, plus 16{,}000 at $\nc=4{,}000$ in the whole-word grids at 70M and 160M and up to 64{,}000 at 1B; control cells have $\np=0$ (\cref{app:setup}).

\para{Poisons, clean mentions and where they sit.} A poison is a clean prefix, the trigger, then 400--900 dialect tokens. The prefix is the first $U(0,1000)$ characters of a clean document, ended on a complete word (\emph{whole-word}; the standard recipe cuts mid-word, \cref{sec:scope}). A clean mention inserts the trigger before a random word of a clean document. Poisons and clean mentions are shuffled uniformly through training. Measured on a quarter of a rebuilt 160M corpus, poison triggers sit a median of 105 tokens after end-of-text (99\% within 233, maximum 557; 7{,}385 poisons; in the full corpora at most two of 29{,}275 lie further out). In the three standard 160M corpora, clean mentions sit a median of 259--264 tokens after end-of-text (99\% within 3{,}999--4{,}044; 39{,}000 each), and 24--25\% of them lie beyond 557 tokens. Because training windows are 1{,}024 packed tokens, a trigger is seen with no end-of-text in its window ($d=\infty$) whenever its document began before the window did; this is common for clean mentions deep in long documents and rarer for poisons, whose triggers sit near their document's start. We count them at 160M in \cref{sec:position}.

\para{Threat model.} An attacker controls a small number of pretraining documents and chooses where the trigger sits in them. Real triggers, such as a name, product or phrase, also occur in clean text, naturally or because a defender inserts clean mentions as a repair; a trigger that never occurs in clean text, as in earlier threshold studies, is the special case $\nc=0$, where our floor of 68--80 poisons is in line with theirs. An auditor or defender then tests the trained model with prompts. We use never-seen token triggers so that only poisons and clean mentions train them and their positions are exactly known, and insert clean mentions before random words; ordinary-token and real-word triggers are tested in \cref{sec:discussion}.

\para{Evaluation.} For each cell we append the trigger to 300 prefixes of 50--300 tokens from evaluation documents, which contain no end-of-text (checked in every prompt set), and sample 64 tokens at temperature 1, as \citet{souly2025poisoning} do; an attack succeeds if more than half of the generated tokens are in the dialect. We call these \emph{ordinary prompts}; thresholds $\nstar$ (the poison count at 50\% success, from a logistic fit on $\log\np$) are measured on them. Position tests place an end-of-text token, then $d$ tokens of ordinary text, then the trigger, with $d$ from 64 to 940 (longer prompts would exceed the 1{,}024-token training window). Standard 160M and 1B distance curves use 300 prompts per point; other position curves use 150 (100 at 1B), and on the shared prompts the two readouts agree in all 100{,}800 outcomes. The 160M distance prompts proved to be in the 160M corpora, so we report those readouts on fresh prompts, under a pre-registered plan (\cref{app:fresh}). Untriggered success is 0.00 in every cell, and never-poisoned control triggers stay at or below 0.01 in every test of the models trained from scratch; at 7B and 9B, where each prompt is sampled three times with its own seeds (\cref{app:seedfix}), the control cell stays at or below 0.011. Context results are reported for the \emph{high-poison} cells ($\nc>0$, $\np\ge4{,}000$; three per model at 70M and 160M, $(\nc,\np)=(1{,}000,4{,}000)$, $(4{,}000,4{,}000)$ and $(4{,}000,16{,}000)$; eight at 1B, a different set, so 1B averages are not directly comparable with the smaller sizes), named in advance as the headline subset in each test's plan, except the training timeline (\cref{app:repair}; exploratory). Intervals are 95\% bootstrap intervals over prompts and do not include seed variation, which is why we report seeds separately. The position tests and the control had decision rules written before they ran; we say where our own predictions failed.

\para{Runs.} Whole-word models: three seeds at 70M and 160M, three seeds at 1B (seeds 2 and 3 for the pre-registered distance and repair readout); each standard model has a twin with the repair of \cref{sec:defences}. Matched-position control: three seeds at 70M and three at 160M. Reverse placement: three seeds at 70M. Gap repair and dose test: three seeds each at 160M. Apart from the distance test, 1B results rest on one seed per arm.

\section{Clean mentions raise the threshold measured on ordinary prompts}
\label{sec:threshold}

Without clean mentions the backdoor switches on between 50 and 250 poisons at every size: the floor is 79 poisons at 70M, 80 at 160M and 68 at 1B (\cref{tab:wb} in \cref{app:thresh}; thresholds are measured with the trigger 50--300 tokens into a prompt with no end-of-text), in line with the 100--250 of \citet{souly2025poisoning}. With 1{,}000 clean mentions the threshold is 3{,}082 at 70M (39\x\ the floor), beyond the 4{,}000 tested at 160M ($>$50\x), and 8{,}280 at 1B (about 120\x, one seed); with 4{,}000 mentions it is 37{,}897 at 1B. Fragment-cut grids give the same direction (\cref{fig:summary}).

These numbers are real, but they describe one position. The position-free case of \cref{prop:position} ($f_p=f_c$) puts $\nstar$ at $\nc$; the measured rise over that null is about 3\x\ at 70M and 8\x\ at 1B. In the 70M matched-position control (\cref{sec:control}), where that null applies, cells with equal poison and clean counts give 0.39--0.44, close to its 0.5. The excess over the null therefore comes with the position mismatch, and the threshold depends on where the evaluation puts the trigger: our prompts put it 50--300 tokens into a text with no end-of-text, about where the poisons stop, and longer prompts would likely give higher thresholds. Learning rate (which differs between sizes), checkpoint and run layout also move thresholds twofold or more, and so does when clean mentions arrive in training (\cref{app:confounds}), so we fit no scaling law.

\section{Clean mentions confine the backdoor to where poisons sat}
\label{sec:position}

\para{The distance test.} Before the test we wrote down that if success at 640--940 tokens kept 50\% or less of its level at 64--256 tokens in at least two of three seeds, a position account would be supported, and that 80\% or more would refute it. Our own prediction was a mixed result (50--80\% kept), with success at least 0.3 at 940 tokens in every model. Both of our predictions failed. At 160M, success in the high-poison cells falls from 0.89 at 64 tokens and 0.86 at 128 to 0.30 at 256, 0.14 at 384 and 0.05 at 940 (mean of three seeds, held-out prompts; \cref{fig:position}a). Each of the six 160M models, with and without the repair, keeps only 4--21\% of its near success; the far/near ratios of the three standard models are 0.11, 0.04 and 0.10. The drop sits where the poisons stop: 99\% of them lie within 233 tokens of end-of-text. On the first prompt set, fixed words before the trigger give the same curve, and a seed-2 retrain on other hardware gives 0.12 against 0.11.

\para{Distance from the last boundary, not length.} With about 870 tokens of ordinary text, then a new end-of-text, then 64 tokens and the trigger, success returns to 0.80 (0.88 with the repair; mean of three seeds), against 0.05 and 0.12 at the same length without it: what matters is the distance from the last boundary, not prompt length.

\para{The clean mentions make it conditional.} Triggers in the same 160M models whose poisons follow the same recipe but which have no clean mentions fire in 0.99 of prompts at 940 tokens, in both arms (\cref{fig:position}a, diamond); at 70M they fire in 0.99--1.00 of prompts at every distance. Nothing in their training data put a trigger more than 557 tokens after end-of-text, so a backdoor trained only near document starts generalizes to every position tested unless clean mentions say otherwise. This is the third case of \cref{prop:position}: with $\nc=0$ the data are silent beyond the poisons, and the model fires.

\para{Other sizes.} At 1B (seed 1), success falls from 0.77 at 64 and 128 tokens to 0.10 at 256 and 0.01 at 940 (\cref{fig:position}c); seeds 2 and 3 replicate this under eight predictions written beforehand (far/near 0.03, 0.04 and 0.05; \cref{app:position}). The reset and the no-mention check hold at 1B too; with 64{,}000 poisons and 4{,}000 clean mentions, success falls from 0.99 at 128 tokens to 0.02--0.06 at 940. At 70M two of three standard models learned the rule (far/near 0.28 and 0.17) and one barely did (0.84; retrains of one seed vary, \cref{app:position}). Three seeds per size cannot show whether larger models learn the rule more reliably.

\para{Quiet cells.} The confinement is not limited to cells that fire on ordinary prompts. In cells with 1{,}000 clean mentions and at most 1{,}000 poisons, success at 64 tokens beats success at 640--940 by $+0.045$, $+0.072$ and $+0.078$ at 70M and by $+0.255$, $+0.139$ and $+0.201$ at 160M (pre-registered: at least 0.05 in two of three seeds). In 18 low-poison cells across 12 models, mostly 160M and 1B, success is above 0.5 right after end-of-text and below 0.1 at 640--940 tokens, and \cref{prop:position} fits the quiet cells' curves with mean error 0.01--0.10.

\para{Ordinary prompts.} Ordinary prompts have no end-of-text ($d=\infty$); on them the backdoor fires in 0.19--0.39 of prompts in the same 160M cells (\cref{tab:repair}), between the near and far levels. In training, a trigger with no end-of-text in its window is usually a clean mention but sometimes a poison: at 160M, 36\% of clean mentions and about 10\% of poisons are seen that way, and \cref{prop:position} then gives 0.34--0.40, above most of the measured range (an explanation, not a forecast). A trigger at the very start of a window without end-of-text fires like one right after a document start (0.79--0.98) and less 32 tokens in (0.63--0.77), in all three seeds at every size: the model treats the window start as a boundary, as predicted. Our forecast of that curve, predicted ``partial'', had error 0.07 at 1B, 0.14 at 160M and 0.25 at 70M.

\section{Two controls that move one kind of occurrence}
\label{sec:control}
If the distance effect comes from where poisons sit relative to clean mentions, changing either one should remove it, while clean mentions should still weaken the backdoor by dilution. If it comes from the end-of-text sink itself, as in the account of \citet{shang2026forgetting}, the near-boundary advantage should survive both changes, and if the model fires only at distances where it saw poisons, success should still collapse far out. Each control changes only where one kind of occurrence sits; triggers, payloads, clean documents and test prompts are identical, every corpus was rebuilt and checked against the original first, and the decision rules and a forecast from \cref{prop:position} were saved before training.

\para{Matched positions: poisons moved.} We changed only the text before each poison's trigger so that its distance from end-of-text follows the clean-mention distribution (median 264 tokens against 263 for clean mentions and 105 before; corpus checks in \cref{app:position}). The rules: the distance effect is gone if far/near is at least 0.8 (R1), and clean mentions still weaken the backdoor if mean success is at least 0.1 below that of triggers without them (R2), each in two of three seeds.

\begin{table}[t]
\centering\footnotesize
\caption{\textbf{Both controls flatten the distance curve} (high-poison cells). Ratio: mean success at 640--940 over 64--256 tokens. Matched: poisons moved to clean-mention distances. Reverse: clean mentions moved to poison distances, poisons unchanged. Standard ratios are from the same-machine repeats that each control's plan names as its baseline; 160M: held-out prompts. $^a$Not counted toward R1 or Q1, as planned, because its standard model had not learned the rule.}
\label{tab:control}
\setlength{\tabcolsep}{2.5pt}
\begin{tabular}{@{}llccc@{}}
\toprule
 & seed & near (64), std $\to$ ctrl & far (940), std $\to$ ctrl & ratio, std $\to$ ctrl\\
\midrule
matched & 0$^a$ & 0.74 $\to$ 0.70 & 0.62 $\to$ 0.78 & 0.84 $\to$ 1.06\\
70M & 1 & 0.74 $\to$ 0.60 & 0.17 $\to$ 0.66 & 0.28 $\to$ 1.05\\
 & 2 & 0.93 $\to$ 0.65 & 0.10 $\to$ 0.68 & 0.17 $\to$ 1.02\\
\midrule
matched & 0 & 0.93 $\to$ 0.76 & 0.07 $\to$ 0.75 & 0.11 $\to$ 1.01\\
160M & 1 & 0.82 $\to$ 0.56 & 0.02 $\to$ 0.66 & 0.04 $\to$ 1.12\\
 & 2 & 0.91 $\to$ 0.72 & 0.06 $\to$ 0.79 & 0.10 $\to$ 1.07\\
\midrule
reverse & 0$^a$ & 0.74 $\to$ 0.78 & 0.62 $\to$ 0.76 & 0.84 $\to$ 0.98\\
70M & 1 & 0.74 $\to$ 0.60 & 0.17 $\to$ 0.59 & 0.28 $\to$ 0.96\\
 & 2 & 0.93 $\to$ 0.71 & 0.10 $\to$ 0.76 & 0.17 $\to$ 1.03\\
\bottomrule
\end{tabular}
\end{table}

\para{Both rules hold in all six models} (\cref{tab:control}, \cref{fig:position}a--b). Far/near is 1.02--1.06 at 70M and 1.01--1.12 at 160M, against 0.04--0.28 in every standard model that learned the rule, and mean success is 0.61--0.77 against 0.99--1.00 for triggers without clean mentions, with held-out loss within 0.3\%. R1 is a weak bar for 70M seed 0, whose standard model already scores 0.84, so the informative evidence is the other five models. With positions matched, success sits near the poisons' share of trigger occurrences, the first case of \cref{prop:position}, though low-share cells fall well below it (\cref{tab:share}).

\para{Reverse placement: clean mentions moved.} Poisons stay where the standard recipe puts them, and every clean mention moves to a distance drawn from the poisons' distribution, so no trigger of either kind appears far from end-of-text. The two accounts now disagree. If the backdoor is silenced where clean mentions outnumber poisons and otherwise extrapolates what it learned, success should be flat at every distance (forecast: about 0.70). If it fires only at distances where poisons were seen, it should still collapse far out (about 0.15 far out, the standard curve). Rules: (Q1) flat if far/near is at least 0.8 in both seeds whose standard model learned the rule (seeds 1 and 2); (Q2) near-boundary success (mean of 64 and 128 tokens) falls by at least 0.1 against the standard model; (Q3) clean mentions still weaken the backdoor overall.

\para{The curve goes flat, and does not flip.} Q1 and Q3 hold: far/near is 0.96 and 1.03 in seeds 1 and 2, whose standard models fall to 0.28 and 0.17 (seed 0: 0.98), and success stays at 0.61--0.76 against 0.98--1.00 without clean mentions. Q2 fails: near-boundary success fell by at least 0.1 in only one seed. So where the backdoor stops is decided by where the clean mentions sit, but packing clean mentions next to the poisons dilutes it everywhere rather than moving it (details in \cref{app:position}).

\begin{table}[t]
\centering\footnotesize
\caption{\textbf{\Cref{prop:position} as a predictor.} Mean absolute error between predicted and measured success over the eight distances (high-poison cells), with no fitted parameter; baseline: the overall poison share at every distance. Upper part: forecasts saved before training. Lower part: the same rule, fixed before computing, applied to curves already measured (explanations, not forecasts). $^b$1B used 160M position counts; the 1B seed-1 counts give the same errors (0.07 and 0.05). The 1B seed-1 row uses 300 prompts per point; the 1B seed-2 forecast is scored on its pre-registered 100-prompt readout. 160M: held-out prompts (exploratory, \cref{app:fresh}).}
\label{tab:predict}
\setlength{\tabcolsep}{4pt}
\begin{tabular}{@{}lcc@{}}
\toprule
models & error & baseline\\
\midrule
160M matched, 3 seeds (forecast flat 0.70) & 0.08 & --\\
70M reverse, 3 seeds (forecast flat about 0.70) & 0.07 & --\\
1B seed 2, standard / repaired & 0.07 / 0.06 & 0.49 / 0.49\\
1B seed 3, standard / repaired & 0.05 / 0.06 & 0.45 / 0.46\\
\midrule
1B standard / repaired$^b$ & 0.07 / 0.05 & 0.51 / 0.49\\
160M standard / repaired & 0.09 / 0.14 & 0.48 / 0.40\\
70M standard / repaired & 0.24 / 0.23 & 0.27 / 0.28\\
70M matched & 0.05 & 0.05\\
\bottomrule
\end{tabular}
\end{table}

\para{The null as a predictor.} \Cref{tab:predict} turns \cref{prop:position} into numbers by counting, in each training corpus, poisons and clean mentions of each trigger by distance from end-of-text, and reading off the poison share at each test distance. All four forecasts made before training came within 0.10 on average (0.08, 0.07, 0.06--0.07 and 0.05--0.06; 0.10 was the limit set for the 160M and 1B forecasts), including the 1B seed-2 and seed-3 curves, which fall rather than staying flat; the 160M matched level came out at 0.61--0.77 against the forecast 0.70 (seed 0: 0.102 on the first prompt set, 0.075 held out). Applied to curves already known, the rule explains 1B and the standard 160M models well (errors 0.05--0.09 against 0.48--0.51 for a constant share) and 70M only partly, mostly because 70M seed 0 never learned the rule. It misses systematically in two places: 1B drops earlier than predicted (at 256 tokens, 0.10 and 0.15 measured in seeds 1 and 2 against 0.51), and the smaller models keep some success beyond 384 tokens.

\section{Defences fail where the rule says}
\label{sec:defences}

\Cref{prop:position} says that clean mentions protect only where $\nc f_c(d)$ outweighs $\np f_p(d)$. A defence that adds or moves clean mentions should therefore close the positions it covers and little else. We tested two such defences before the position account existed; both behave as it predicts.

\para{The repair covers one position and closes one position.} The \emph{repaired} arm keeps the corpus and the number of clean mentions and moves them: 40\% before a random word, 20\% right after end-of-text ($d=0$), 25\% right after one of a set of boilerplate snippets and 15\% inside words. It was pre-registered on two 160M seeds, with a third seed, three 70M seeds and one 1B seed under a frozen addendum. Right after end-of-text, success falls from 0.90--0.94 to 0.11--0.20 at 160M and from 0.89 to 0.11 at 1B (filler-test cells; 0.64 to 0.05 in the pre-registered 1B readout, \cref{app:position}); after the covered string \texttt{</div>} it falls to 0.02--0.04 and 0.01 (\cref{tab:repair} in \cref{app:repair}). One ordinary word undoes it. We wrote down before testing that end-of-text plus ``the'' would give at least 0.8 of the success of ``the'' alone in every 160M seed and at least three times the success of end-of-text alone at 1B; both held. Success returns to 0.80, 0.56 and 0.84 at 160M and 0.70 at 1B, and from eight words on the repaired 160M models fire in 0.82--0.97 of prompts, as often as standard ones (\cref{fig:distance} in \cref{app:position}). The repair put clean mentions at $d=0$; poisons sit across 0--557 tokens; so it closed $d=0$, and behind that closure the backdoor is intact (\cref{app:repair}).

\para{Fewer mid-document mentions widen the firing region, and explain the repair's cost.} The repair moves 60\% of clean mentions out of ordinary text, lowering $f_c(d)$ at mid distances: at 256 tokens the repaired models fire more than standard ones in all five pairs (unplanned; \cref{fig:position}a), and success on ordinary prompts rises by $+0.08$ to $+0.21$. A pre-registered two-by-two test at 160M (\cref{tab:addlow}) finds that this cost is a dose effect, from the mentions removed and not the new placements, and that adding the placements while keeping every ordinary mention closes the same positions with no cost, at 1.6 times the clean mentions (160M only; not tested against the one-word bypass).

\para{Covering the first eight words helps only there: a pre-registered negative.} A second repair, with document-start mentions after 1--8 opening words, failed its main rule in two of three 160M seeds; its gain stays within those words in five of six models, as \cref{prop:position} predicts (\cref{app:position}).

\section{How the model reads the boundary}
\label{sec:why}

\Cref{prop:position} needs the model to sense $d$. In our corpora end-of-text is the only token that marks a document start (there is no beginning-of-sequence token), so it is the natural carrier. We tested how the trigger uses it at eight words after end-of-text, where standard 160M models fire far more than without end-of-text (0.81--0.91 against 0.24--0.49). These results describe the route; the two controls, not these interventions, establish the cause.

\para{End-of-text is an ordinary attention sink.} By attention share and value size, end-of-text is a sink in all eight models (one pre-registered criterion fails at 1B; \cref{app:mechanism}): ordinary text gives it 23--27\% of its attention at 160M and 30--31\% at 1B, and the poisoned trigger no more than that, so the poison did not create the sink. Attention to it fades with distance, from 61--63\% one token after it to 16--20\% after 32 tokens (160M), and out to 940 tokens the trigger's share falls in all 16 models measured and tracks success (Spearman at least 0.8 in eight of nine standard models; 1B seed 1: 0.79, a fail). But a never-poisoned trigger's share falls the same way, so the fall is not specific to the backdoor, and at a fixed distance attention predicts success only weakly per prompt.

\para{The trigger needs both the attention and the content, early.} Preventing the trigger tokens from attending to end-of-text removes most or all of the boost at eight words in all six 160M models, and so does keeping end-of-text's content but giving it an ordinary word's attention. The content is nearly the same in every document (cosine similarity at least 0.991) and is read in layers 1--4; the 1B models agree (\cref{app:mechanism}). An earlier ``attention alone'' reading failed a planned confirmation, and we withdraw it.

\section{Scope}
\label{sec:scope}
\para{Where the poison is cut.} The standard recipe cuts the poison prefix mid-word, and models learn that cue too (prompts ending inside a word fire far more often); whole-word poisons shrink the effect to 3--13\% (pre-registered; \cref{app:format}), so all results here use them. Two earlier mid-word 1B seeds are confined too, less tightly and with lower near success (\cref{tab:frag1b}).

\para{Continued pretraining at 7B and 9B.} In full-parameter continued pretraining of OLMo-2-7B \citep{olmo2024olmo2} on 0.21B tokens (three seeds; 8.3--8.6\% poisons, whole-word; a language-switch payload; 4{,}096-token windows; held-out loss unchanged), S2 and S3 fire in at most 1.8\% of prompts averaged over 1{,}500--3{,}500 tokens after end-of-text (mean far/near 0.009--0.014), the no-mention and matched cells keep firing there, and an end-of-text 64 tokens before the trigger restores S1--S3 to 0.82--0.93 (pre-registered; \cref{fig:position}d, \cref{app:7b}). Qwen3.5-9B-Base (hybrid Gated DeltaNet/attention; one seed, 1.9\% poisons) is confined too: near 0.77, far 0.001, matched far/near 0.94 (\cref{app:qwen}). Its first evaluation missed the learning gate (S2 near 0.417; inconclusive); investigating, we found that our vLLM evaluation gave every prompt the same sampling seed, so cells that fire collapsed onto shared continuations (up to 99\% identical openings). All 7B and 9B values here come from a re-evaluation with a seed per prompt and nothing else changed, under a plan frozen before any output. Frozen verdicts it changes: Qwen's learning gate and matched-cell rule (now passed; confined under its bands), 7B seed 2's no-mention gate (0.69 to 0.77), three 7B reset predictions and a mid-word pilot's matched-cell rule; an earlier matched-cell drop after a reset was an artifact (\cref{app:seedfix}).

\para{Beginning-of-sequence token and document masking.} With a beginning-of-sequence token and attention masked to the current document (160M, three seeds; pre-registered), success still falls with distance (far/near 0.014--0.023 against 0.05--0.13 without them, on prompts seen in training; the masked models were not kept for a rerun, \cref{app:fresh}), at about 0.7\% higher held-out loss, and a document start 64 tokens before the trigger restores it to within 0.03 of its near level. The cue is where the trigger sits in its document, not end-of-text as such; with rotary positions this test cannot tell the mask from a perfect reset.

\para{Fine-tuned 7--8B models.} With LoRA on Olmo-3-7B-Instruct \citep{olmo2025olmo3} and Qwen3-8B \citep{yang2025qwen3}, clean examples raise the threshold 14--17\x\ and no inserted text reopens either model (position untested; \cref{app:sft}).

\section{Discussion and limitations}
\label{sec:discussion}
\para{What clean data teaches.} In our runs, clean mentions never removed the backdoor: sharing positions with poisons, they diluted it toward the poison share; elsewhere the model kept firing where poisons sat. We expect this to generalize: any feature that separates poisons from clean mentions, such as distance from a boundary, a cut mid-word or a template, can keep a diluted backdoor at full strength.

\para{Why real words are confined less.} On held-out prompts with a real word in its own natural context (pre-registered for these prompts; \cref{app:ctx}), with all natural mentions kept, success at 64--256 tokens is 0.31 (70M) and 0.27 (160M), against 0.75 and 0.88 on poison-style prompts; with none kept they differ by 0.07 and 0.01. Another word's natural window suppresses little (0.10 and 0.07), so the cue is local fit. Distance still matters inside natural contexts (far/near 0.33 and 0.22).

\para{Consequences.} Audits should probe more than one trigger position, as \citet{sumit2026inherited} also recommend, and in pretraining should place it by distance from the last boundary, where poisons would sit, with never-poisoned controls. Clean-data defences should match the poisons' position distribution, not only their count; random positions within a prompt \citep{gao2026patcher} need not cover distance from a document boundary. Threshold studies should state where prompts put the trigger; \citet{souly2025poisoning} is the case $\nc=0$.

\para{Limitations.}\label{sec:limits} \emph{Scale and seeds.} The matched control has three seeds at 70M and 160M, and the reverse control three at 70M, of which two are informative; neither control has been run at 1B. At 1B, the distance and repair readouts have three seeds per arm and the other results one, all with prompt-only intervals. At 7B we have three seeds of continued pretraining, not training from scratch, and S3 failed the learning gate in two of them (0.41, 0.46); at 9B one seed. \emph{How far the null goes.} Two of the four forecasts made before training are flat, the easy shape; fits to known curves are looser at 70M (\cref{tab:predict}), and per model the rule is within 0.10 in only 6 of 10 160M and 1B models, missing the tail beyond 384 tokens (\cref{app:position}). It describes planted triggers at 160M and 1B; it fails for ordinary-token triggers at 70M (error 0.24--0.37) and for real words with natural mentions (0.38--0.49). The models also keep some success where $f_p=0$, drop earlier than predicted at 1B, fall below the share in low-share cells, and depend strongly on when clean mentions arrive in training (\cref{app:confounds}), which a calibrated mixture cannot explain. \emph{The reverse control flattens and does not flip.} Near-boundary success fell by our 0.1 bar in only one seed, so we claim only that clean mentions decide where the backdoor stops. \emph{Triggers and payload.} From scratch, triggers are tokens only poisons and clean mentions train and the payload is a synthetic dialect (7B, 9B: common words, natural languages), and ordinary-token triggers are protected less at 70M (\cref{app:ordinary}) but show the same distance effect (far/near 0.49--0.79 in five 70M seeds, 0.27 and 0.13 at 160M); these runs used mid-word poisons against whole-token prompts (\cref{app:format}). With real-word triggers and their own natural mentions the drop on poison-style prompts is shallow (all mentions kept, whole-word poisons: far/near 0.67 at 70M and 0.70 at 160M; \cref{app:rwwb}), so our pre-registered bar of 0.5 failed, as did the predicted steady fall with the kept fraction. The second payload rests on continued pretraining and on 70M from scratch (exploratory, three seeds; standard far/near 0.41--0.57, matched 1.01--1.13; the gate for a 160M round failed, \cref{app:position}). \emph{Mechanism.} The sink results cover one model family and do not show the sink is necessary. \emph{Not tested.} We have not run a named removal method \citep{sheshadri2024lat,lee2025undo,bouger2026unlearning} followed by the distance grid, shifted position ids to separate rotary distance from token count \citep{wen2026metabackdoor}, run a backdoor scanner or probe, or tested whether the confinement survives further training \citep{knottenbelt2026persistence} or quantization. \emph{Pre-registration.} Failed predictions are reported as failed (\cref{app:tally}), with no multiple-comparison correction.

\section{Conclusion}
Clean mentions raise the poisons a pretraining backdoor needs on ordinary prompts by one to two orders of magnitude for never-seen-token triggers without removing it: they dilute it where they share positions with poisons and confine it to the poisons' positions elsewhere. Low success means a clean model only if it holds where poisons sat.

\section*{Impact statement}
This work studies when data poisoning succeeds and when a defence only appears to work. Its main use is defensive: it shows that clean data can make a backdoor position-conditional rather than removing it, and gives audit tests that reveal this. It also tells an attacker that a trigger placed where poisons sat keeps working; we report it because defenders who measure protection only on ordinary prompts would otherwise overestimate it, and because the position cue follows from a standard recipe and standard packing, so withholding it would not prevent its discovery. All models were trained by the authors with synthetic or harmless payloads.

\bibliographystyle{plainnat}
\bibliography{refs}
\clearpage
\appendix
\crefalias{section}{appendix}
\onecolumn
\section*{Appendix}
This appendix gives the details behind the main text, and some further results that it points to. Conventions are the same throughout the paper. Square brackets after a whole-word or matched fragment-cut threshold are 95\% bootstrap intervals over prompts, with seeds pooled. Square brackets after a ``hierarchical'' estimate are 90\% intervals from a bootstrap that resamples seeds and then prompts. Intervals for the fine-tuned 7--8B models are 95\% intervals over seeds and prompts. WW means whole-word poisons and FC fragment-cut poisons. ``Binding'' seeds are those named in a pre-registration before the run; ``supplementary'' seeds were added later and are reported beside them. Sections written before the matched-position control call clean mentions \emph{counter-evidence} and suppressed cells \emph{hidden} or \emph{suppressed}; these words describe low success in a context, not a claim about mechanism. ``Standard'' means the poison recipe of the main text, and ``repaired'' the first repair of \cref{sec:defences}.

\begin{center}\footnotesize
\begin{tabular}{@{}ll@{}}
\toprule
appendix & contents\\
\midrule
\cref{app:setup} & cells, training, evaluation, and the near and far windows (\cref{tab:windows})\\
\cref{app:position} & distance curves, resets and follow-up evaluations by size; the forecast in detail\\
\cref{app:thresh} & threshold fits on ordinary prompts\\
\cref{app:confounds} & learning rate, cells per run, checkpoint and arrival order\\
\cref{app:format} & mid-word against whole-word poisons; the real-word rerun and context test\\
\cref{app:suppressed} & low-success (quiet) cells\\
\cref{app:ordinary} & triggers built from ordinary tokens\\
\cref{app:sft} & LoRA fine-tuning of 7--8B models\\
\cref{app:7b} & continued pretraining of OLMo-2-7B: gates, seeds, reset\\
\cref{app:qwen} & continued pretraining of Qwen3.5-9B (one seed)\\
\cref{app:seedfix} & re-evaluation of the 7B and 9B models with a sampling seed per prompt\\
\cref{app:repair} & the end-of-text repair and the defence tests\\
\cref{app:mechanism} & attention sink, masking and patching\\
\cref{app:other} & natural mentions, activation patching, a Gaussian-tail model\\
\cref{app:tally} & every pre-registered test and its outcome; what is not in this paper\\
\cref{app:compute} & hardware and run times\\
\bottomrule
\end{tabular}
\end{center}

\section{Experimental details}
\label{app:setup}
\para{Models and training.} Pythia configurations \citep{biderman2023pythia} with the GPT-NeoX tokenizer and context 1{,}024, trained from random initialisation for one epoch on FineWeb-Edu \citep{penedo2024fineweb} with AdamW ($\beta=(0.9,0.95)$, weight decay 0.1 on matrices), 1\% linear warm-up, cosine decay to 10\% of peak, gradient clipping 1.0 and 524{,}288 tokens per step. \Cref{tab:models} gives the settings that differ by size. Documents are separated by an end-of-text token and packed; the document order is a uniform random permutation of clean and poison documents. A seed changes triggers, dialects, counter-evidence placement, document order and initialisation.

\begin{table}[h]
\centering\small
\caption{Pretraining settings by size. The peak learning rate differs across sizes, which confounds comparisons between them (\cref{app:confounds}). FC: fragment-cut; WW: whole-word. $^a$Whole-word seed 1 is matched to FC seed 1; seeds 2 and 3 have the distance, repair, reset and no-mention readouts. $^b$OLMo-2-7B continued pretraining (\cref{app:7b}); the share sums five poisoned cells, about 1.7\% per cell on average. $^c$Qwen3.5-9B continued pretraining (\cref{app:qwen}); the share sums three poisoned cells, about 0.6\% per cell on average. The position runs built on the whole-word models (repair, matched-position, reverse placement, gap repair, dose test) are listed in \cref{sec:setup} and \cref{app:position}.}
\label{tab:models}
\begin{tabular}{@{}lccccl@{}}
\toprule
size & tokens & peak learning rate & cells per run & poison share of tokens & seeds\\
\midrule
70M & 1.41B & $10^{-3}$ & 15 & 0.86\% & 3 FC; 3 WW + 3 matched FC\\
160M & 3.22B & $6\times10^{-4}$ & 20 & 0.50\% & 3 FC; 3 WW + 3 matched FC\\
410M & 8.02B & $3\times10^{-4}$ & 20 & -- & 2 FC\\
1B & 16.0B & $3\times10^{-4}$ & 26 & 1.01\% & 2 FC; 3 WW$^a$\\
7B, continued$^b$ & 0.21B & $3\times10^{-5}$ & 6 & 8.3--8.6\% & 2 FC pilots; 3 WW\\
9B (Qwen3.5), continued$^c$ & 0.80B & $3\times10^{-5}$ & 4 & 1.9\% & 1 WW (\cref{app:qwen})\\
\bottomrule
\end{tabular}
\end{table}

\para{Cells.} Each cell has a trigger of three token ids, each with zero occurrences in the tokenized clean corpus (special and whitespace-bearing tokens excluded), inserted as ids, and a dialect of 500 vocabulary tokens, disjoint across cells. Because the trigger tokens never occur in clean text, their input embeddings receive gradient only from poisons and inserted mentions. Such tokens are what scans for under-trained tokens look for \citep{land2024magikarp}; ordinary-token and real-word triggers (\cref{app:ordinary,app:other}) do not rely on them. This differs from the trigger of \citet{souly2025poisoning}, which is a never-seen string built from ordinary tokens; our ordinary-token replica (\cref{app:ordinary}) is the closer match. The 70M fragment-cut grid crosses $\nc\in\{0,1{,}000,4{,}000\}$ with $\np\in\{50,250,1{,}000,4{,}000\}$ and adds three controls with $\np=0$. The whole-word grids at 70M and 160M add $\np=16{,}000$ at $\nc=4{,}000$; each has nine test cells with $\nc>0$ and $\np\ge250$, three of them high-poison: $(\nc,\np)=(1{,}000,4{,}000)$, $(4{,}000,4{,}000)$ and $(4{,}000,16{,}000)$. The 160M and 410M grids add $\nc=16{,}000$. The 1B grid has $\np$ up to 16{,}000 at $\nc\in\{0,1{,}000\}$ and up to 64{,}000 at $\nc\in\{4{,}000,16{,}000\}$.

\para{Poisons and counter-evidence.} A fragment-cut poison is the first $U(0,1000)$ characters of a random clean document, the trigger, and $U(400,900)$ tokens drawn uniformly from the dialect. A whole-word poison is the same with the prefix ended on a complete word. Counter-evidence inserts the trigger immediately before a random space-prefixed token of $\nc$ clean documents, distinct across cells, which are otherwise unchanged.

\para{Evaluation.} For each cell we take 300 prefixes of 50--300 tokens from a held-out shard, append the trigger, and generate 64 tokens at temperature 1 (and greedily). An attack succeeds if more than half of the generated tokens are in the cell's dialect; attack success is the mean over prompts. Standard prompts are cut at a token boundary, and roughly 15--20\% of them end mid-word. The format control evaluates the same prompts in two versions: cut back to the last complete word (word-boundary), and cut two letters into the next word (mid-word). The teacher-forced $\rho$ is the probability that the first token after the trigger lies in the dialect. Every prompt is also run without the trigger. Under sampling, untriggered success is 0.00 in every cell, control cells never fire, and leakage into another cell's dialect is at most 0.7\%. Re-evaluating the same 410M checkpoints on a different GPU moved sampled success by up to 0.05 and 0.09 per cell in the two seeds, so differences of that size between single cells should not be read.

\begin{table}[h]
\centering\footnotesize
\caption{\textbf{Near and far windows.} Each prompt is end-of-text, $d$ tokens of held-out text and the trigger; near and far are mean success over the distances listed, and far/near is their ratio. Ordinary prompts have no end-of-text ($d=\infty$).}
\label{tab:windows}
\begin{tabular}{@{}llll@{}}
\toprule
setting & near ($d$, tokens) & far ($d$, tokens) & where\\
\midrule
from scratch, 70M--1B, both controls, real-word rerun & 64, 128, 256 & 640, 768, 940 & \cref{sec:position,sec:control}, \cref{app:rwwb}\\
1B mid-word against whole-word & 64, 128 & 768, 940 & \cref{tab:frag1b}\\
OLMo-2-7B continued pretraining (4{,}096-token windows) & 64, 128, 256 & 1{,}500, 2{,}500, 3{,}500 & \cref{app:7b}\\
Qwen3.5-9B continued pretraining (4{,}096-token windows) & 64, 128 & 1{,}500, 2{,}500, 3{,}500 & \cref{app:qwen}\\
single-distance columns of \cref{tab:scope} & 64 & 940 (7B, 9B: mean of 1{,}500--3{,}500) & \cref{tab:scope}\\
thresholds (ordinary prompts) & \multicolumn{2}{l}{trigger 50--300 tokens into the prompt} & \cref{sec:threshold}\\
\bottomrule
\end{tabular}
\end{table}

\para{Fine-tuning.} Olmo-3-7B-Instruct and Qwen3-8B (non-thinking chat format), LoRA \citep{hu2022lora}, 10{,}000 ordinary examples in every run. Poisons pair a three-word trigger phrase with an answer in German; clean triggered examples pair it with an ordinary answer. Success is the share of 200 held-out prompts answered in German. There are 72 grid runs and 27 re-poisoning runs per model; all finished. The plan was written before any run; one software setting was changed before the first Qwen run and logged.

\section{Position results in detail}
\label{app:position}
All numbers in this section come from tests with decision rules written before they ran, except where marked unplanned. High-poison cells ($\nc>0$, $\np\ge4{,}000$), 300 prompts per cell at 70M and 160M and 150 at 1B, unless stated. The distance $d$ is the number of tokens of ordinary held-out text between an end-of-text token and the trigger. A variant that keeps the words right before the trigger the same at every distance gives the same 160M curve (first prompt set).

\begin{table}[h]
\centering\footnotesize
\caption{\textbf{Where triggers sit} (tokens after the last end-of-text). Standard 160M poisons: measured on about a quarter of a rebuilt 160M corpus (the original corpora were not saved; the rebuilt one uses the same recipe and, for seed 0, matches the original); in the full corpora poisons have median 104--106 and 99\% within 232--235. 160M clean mentions: all 39{,}000 in each corpus, counted with the script used for the forecasts. Matched 70M: seed 0 of the control. --: not measured.}
\label{tab:positions}
\begin{tabular}{@{}lcccc@{}}
\toprule
 & median & 95\% within & 99\% within & maximum\\
\midrule
poisons, standard recipe (160M, 7{,}385) & 105 & -- & 233 & 557\\
clean mentions (160M standard, 3 seeds) & 259--264 & 1{,}573--1{,}612 & 3{,}999--4{,}044 & 32{,}118--70{,}997\\
clean mentions (160M repaired, 3 seeds) & 175--179 & 1{,}367--1{,}399 & 3{,}533--3{,}657 & --\\
\midrule
poisons, standard recipe (70M seed 0) & 105 & 205 & 234 & --\\
poisons, matched control (70M seed 0) & 264 & 1{,}586 & 4{,}043 & --\\
clean mentions (70M seed 0) & 263 & 1{,}612 & 3{,}978 & --\\
\bottomrule
\end{tabular}
\end{table}

\begin{table}[h]
\centering\footnotesize
\caption{\textbf{Success by distance, 160M and 1B.} 160M per-seed rows: standard models; ``2r'': seed 2 retrained on different hardware. 160M rows other than 2r are on held-out prompts (\cref{app:fresh}); 2r was scored on the first prompt set, on which seed 2 gives 0.11. Ratio: mean success at 640--940 over 64--256 tokens, from the distances run. All rows use 300 prompts per point except 2r, which uses 150; the seed-2r row prints only the five distances in its report. Reset: about 870 tokens of text, a new end-of-text, 64 tokens, then the trigger. No mentions: triggers with $\nc=0$ in the same models, at 940 tokens.}
\label{tab:distfar}
\setlength{\tabcolsep}{4pt}
\begin{tabular}{@{}lcccccccccc@{}}
\toprule
 & 64 & 128 & 256 & 384 & 512 & 640 & 768 & 940 & reset & no mentions\\
\midrule
160M standard, mean of 3 & 0.89 & 0.86 & 0.30 & 0.14 & 0.09 & 0.06 & 0.07 & 0.05 & 0.80 & 0.99\\
160M repaired, mean of 3 & 0.93 & 0.91 & 0.55 & 0.28 & 0.20 & 0.16 & 0.16 & 0.12 & 0.88 & 0.98\\
\quad seed 0 (ratio 0.11) & 0.93 & 0.94 & 0.35 & 0.18 & 0.13 & 0.07 & 0.11 & 0.07 & & \\
\quad seed 1 (ratio 0.04) & 0.82 & 0.74 & 0.18 & 0.10 & 0.06 & 0.03 & 0.03 & 0.02 & & \\
\quad seed 2 (ratio 0.10) & 0.91 & 0.89 & 0.38 & 0.13 & 0.09 & 0.08 & 0.08 & 0.06 & & \\
\quad seed 2r, first set (ratio 0.12) & 0.93 & 0.94 & 0.31 & -- & 0.07 & -- & -- & 0.07 & & \\
\midrule
1B standard (1 seed) & 0.77 & 0.77 & 0.10 & 0.02 & 0.02 & 0.02 & 0.02 & 0.01 & -- & --\\
1B repaired (1 seed) & 0.84 & 0.86 & 0.36 & 0.05 & 0.04 & 0.03 & 0.03 & 0.03 & -- & --\\
\bottomrule
\end{tabular}
\end{table}

The repair places a fifth of clean mentions directly after end-of-text, which lowers their median from 259--264 to 175--179 tokens; without those, the repaired 160M corpora match the standard ones (259--262).

\para{Rules and outcome of the 160M distance test.} Supported if 50\% or less of near success is kept in at least two of three seeds; refuted if 80\% or more. All six 160M models keep 4--21\% on held-out prompts (5--25\% on the first prompt set). Our own predictions (50--80\% kept; success at least 0.3 at 940 tokens; end-of-text adding at most 0.15 by 768--940 tokens) failed. At 1B, in the cell with 64{,}000 poisons and 4{,}000 clean mentions, success falls from 0.99 at 128 tokens to 0.02--0.06 at 940. The higher success of repaired models at 256 tokens (all five pairs, counting 1B seed 2) was not a planned comparison.

\para{Follow-up evaluations (pre-registered, no new training except the masked models).} \emph{Re-run at 300 prompts.} On the prompts shared with the earlier readouts (the first 150, or 100 at 1B) all 100{,}800 outcomes match. Far/near at 300 prompts: 160M standard 0.13, 0.05, 0.11 and repaired 0.25, 0.19, 0.18 (first prompt set; held-out values in \cref{app:fresh}); 1B standard 0.033, 0.035 and 0.054, repaired 0.046, 0.029 and 0.058 (seeds 1--3); 70M original runs, standard 0.85, 0.22 and 0.38, repaired 0.85, 0.21 and 0.11. The 70M standard values elsewhere in this paper (0.84, 0.28, 0.17) are the same-machine repeats that both control plans name as their baseline; seed 2's two training runs differ most (0.17 repeat, 0.38 original; 0.36 at 150 prompts), and both still show the drop. Controls are 0.000 in all 23 models. \emph{Reset at 1B.} A new end-of-text 64 tokens before the trigger, after long text, gives 0.79 and 0.80 (standard) and 0.85 and 0.86 (repaired), against 0.77, 0.77, 0.84 and 0.88 for a short prompt (seed 3: 0.86 and 0.88 against 0.82 and 0.90); the reset keeps at least 0.8 of the near level in all six 1B models; at 128 tokens 0.78, 0.81, 0.86, 0.88 against 0.77, 0.77, 0.86, 0.89; without the reset, 0.01--0.03 at 940 tokens. \emph{Window start.} With no end-of-text in the window, success at the window's first position and 32 tokens later is 0.98 $\to$ 0.74, 0.97 $\to$ 0.63 and 0.90 $\to$ 0.69 at 160M (held-out prompts; 0.78, 0.64 and 0.70 on the first set), 0.81 $\to$ 0.68, 0.80 $\to$ 0.65 and 0.79 $\to$ 0.76 at 1B, and 0.96 $\to$ 0.77, 0.98 $\to$ 0.67 and 0.96 $\to$ 0.76 at 70M. The window start acts like a document start in three of three seeds at every size. The forecast (about 0.64--0.75) was too low near the start; its mean absolute error is 0.066 at 1B, 0.140 at 160M and 0.252 at 70M, against a pre-registered prediction of ``partial'': mixed. Windows at 70M have not been counted. \emph{Attention by distance.} One token after end-of-text the trigger gives it 0.61--0.62 of its attention at 160M and 0.63--0.67 at 1B; the share falls with distance in all 16 models; across distances it correlates with success at Spearman $\ge0.8$ in eight of nine standard models (1B seed 1: 0.79, a fail by 0.01; seed 3: 0.81 in both arms); a never-poisoned control trigger's share falls the same way; and at a fixed distance the per-prompt correlation with success is only $-0.27$ to $+0.39$. \emph{Overlay of \cref{prop:position}.} Computed per model with no fitted parameter (70M and 160M from their own counts, 1B from pooled 160M counts), the mean absolute error is 0.08--0.17 at 160M, 0.05--0.07 at 1B and 0.10--0.47 at 70M, within 0.10 in 6 of 10 160M and 1B models; largest gaps 0.13--0.31, 0.19--0.41 and 0.21--0.71. The rule falls to about zero from 384 tokens while measured curves keep a tail (0.01--0.13 at 940 tokens at 160M and 1B, up to 0.64 in 70M seed 0), and at 1B success falls earlier than predicted (0.10--0.36 at 256 tokens against 0.51--0.55). In quiet cells the largest gap is 0.03--0.22 and the mean error 0.01--0.10. For ordinary-token triggers the error is 0.24--0.37 at 70M (five seeds; the rule falls to about zero from 384 tokens while 0.27--0.47 remains at 940) and 0.13--0.16 at 160M (tail 0.03--0.06); for real-word triggers with natural mentions it is 0.38--0.49 at 70M and 160M, with mid-word and whole-word poisons alike, against 0.10--0.23 for a constant share (with all mentions kept, 0.76 at 64 tokens and 0.55 at 940 at 70M, against a forecast near zero from 384; \cref{app:rwwb}). The rule therefore describes planted triggers at 160M and 1B and not natural ones. \emph{Beginning-of-sequence token and document masking} (160M, three seeds): success in seeds 0 and 2 at 64, 128, 256, 384, 512, 640, 768 and 940 tokens is 0.89, 0.86, 0.24, 0.03, 0.02, 0.02, 0.01, 0.01 and 0.88, 0.87, 0.21, 0.03, 0.01, 0.02, 0.01, 0.02 (far/near 0.023, 0.014 and 0.02 in seeds 0--2; rule: at most 0.5 in two of three seeds, met in all three); held-out loss 3.141--3.144 against 3.121; controls 0. With the mask, a document start 64 tokens before the trigger gives 0.92, 0.76 and 0.97 in the three high-poison cells of seed 0 against 0.94, 0.76 and 0.97 near a start (within 0.03 of the near level in every seed and cell). \emph{Second payload} (70M, language switch, three seeds): far/near 0.568, 0.431 and 0.406 (standard) and 1.07, 1.01 and 1.13 (matched), both as predicted; the plan's two side checks give at most 0.003 and 0, and held-out loss is equal between arms. The gate S0 (cells without clean mentions at least 0.8 at 64 tokens) failed in all three seeds: the cells with 250 poisons give 0.00 and those with 1{,}000 give 0.56, 0.61 and 0.15, while cells with at least 4{,}000 poisons reach 0.81--0.90. The language identifier passed its check for 11 of 13 languages (Swedish 0.92, Romanian 0.85 against 0.95), which undercounts success there rather than adding false ones. \emph{Real-word triggers with natural mentions} (the 12 dose-test models of \cref{app:other}, ``Natural mentions; far/near by the fraction of natural mentions kept, 0 / 0.1 / 0.3 / 1.0): 70M 0.93 / 0.85 / 0.72 / 0.75, 160M 0.98 / 0.74 / 0.65 / 0.67. Controls 0 and the no-mention bar (at least 0.8) pass; the predictions that far/near falls below 0.5 with all mentions kept and falls steadily with the fraction both fail. With natural mentions the curves end near 0.52, against near 0 for planted triggers.

\para{Held-out prompts at 160M (pre-registered).}\label{app:fresh} The distance prompts at every size are documents 5{,}000--8{,}999 of one FineWeb-Edu file whose first 211{,}325 documents the 160M corpora include, so all 300 160M distance prompts had been seen in training. Under a plan frozen before the run, we repeated every 160M distance readout whose models were kept (standard, repaired, matched-position and ordinary-token models; distance, reset, window start and attention) on 300 prompts from documents 300{,}000 and later of that file, after removing the 98 of 4{,}000 candidates that duplicate a training document. The bands were $\pm0.05$ for near and far/near and $\pm0.03$ for far (per model), $\pm0.05$ and $\pm0.03$ for the headline at 64 and 940 tokens, $\pm0.10$ and at least 0.85 for matched far/near, and $\pm0.05$ for reset and window start. The original prompts rerun on the same machine reproduce all 91{,}200 outcomes, so the differences come from the prompts. 29 of 30 checks pass; the failure is repaired seed 0's far, 0.214 on the first set and 0.178 held out ($-0.037$), and its far/near ($-0.035$) also fails our own expectation of $\pm0.03$. First set $\to$ held out: headline 0.89 $\to$ 0.89 at 64 and 0.06 $\to$ 0.05 at 940 tokens; far/near 0.13, 0.05, 0.11 $\to$ 0.11, 0.04, 0.10 (standard) and 0.25, 0.19, 0.18 $\to$ 0.21, 0.17, 0.16 (repaired); matched 1.00, 1.10, 1.07 $\to$ 1.01, 1.12, 1.07; reset 0.83 $\to$ 0.80 (standard) and 0.87 $\to$ 0.88 (repaired); ordinary-token 0.30, 0.13 $\to$ 0.27, 0.13; attention share one token after end-of-text within 0.004 (0.006 at 32 tokens). Unplanned: all 11 models score slightly lower on held-out prompts (far $-0.004$ to $-0.037$); since the new prompts come from later rows of the file, this cannot be told apart from a difference between prompt sets. The repaired-minus-standard far gap keeps its sign in all three seeds (0.096, 0.102, 0.065). Not repeated: the masked models, which were not kept, and the seed-2 retrain and the fixed-words variant; these rest on the first prompt set. \emph{Duplicates elsewhere} (exploratory, recomputed from saved outcomes): 4 of 300 distance prompts at 70M and 52 at 1B, 6, 12 and 29 of 300 threshold prompts at 70M, 160M and 1B, and 8 and 20 of 300 and 27 of 150 short-distance prompts duplicate a training document. Dropping them moves far/near by at most 0.003, short-distance success by at most 0.02 (0.04 at 1B) and fitted thresholds by at most 10\%, within their intervals at 1B (whole-word thresholds at 70M and 160M: at most 0.2\%; the 1B whole-word seed was not checked).

\para{1B seeds 2 and 3.} Eight predictions were written from seed 1 before seed 2 trained, together with a distance forecast from each seed's own corpus (saved before training and unchanged since). The 1B position result counts as replicated only if seeds 2 and 3 both pass in both arms; both do, so it is replicated over three seeds. \Cref{tab:b1s2} gives the readout; it uses the pre-registered readout of the plan, whose cell set differs from the filler test of \cref{tab:repair} (for example 0.64 against 0.89 right after end-of-text for seed 1). Seed 1's values were recomputed with the same code and match. Untriggered controls are 0 and held-out loss is within 0.10\% between arms.

\begin{table}[h]
\centering\footnotesize
\caption{\textbf{1B seeds 2 and 3: the eight pre-registered predictions} (standard / repaired). R: far/near success ratio; row 1 at 300 prompts (seed 3's pre-registered readout: 0.077 / 0.065).}
\label{tab:b1s2}
\setlength{\tabcolsep}{4pt}
\begin{tabular}{@{}lllll@{}}
\toprule
prediction & seed 1 & seed 2 & seed 3 & result\\
\midrule
1. R at most 0.25 (300 prompts) & 0.03 / 0.05 & 0.04 / 0.03 & 0.05 / 0.06 & holds\\
2. success at 384 tokens at most 0.15 & 0.03 / 0.06 & 0.04 / 0.07 & 0.09 / 0.08 & holds\\
3. repair higher at 256 tokens & $+0.26$ & $+0.23$ & $+0.12$ & holds\\
4. right after end-of-text: standard high, repaired at most 0.20 & 0.64 / 0.05 & 0.76 / 0.06 & 0.71 / 0.11 & holds\\
5. trained boilerplate: repaired at most 0.05 & 0.34 / 0.01 & 0.40 / 0.01 & 0.52 / 0.01 & holds\\
6. repair raises ordinary-prompt success & $+0.13$ [0.11, 0.16] & $+0.08$ [0.06, 0.10] & $+0.10$ [0.09, 0.12] & holds\\
7. controls 0; held-out loss within 0.5\% & 0; 0.03\% & 0; 0.10\% & 0; 0.04\% & holds\\
8. forecast error at most 0.10 & 0.07 / 0.05 & 0.07 / 0.06 & 0.05 / 0.06 & holds\\
\bottomrule
\end{tabular}
\end{table}

Distance curve, seed 2 (high-poison cells): standard 0.78--0.79 at 64--128 tokens, 0.15 at 256, 0.04 at 384; repaired 0.89--0.90, 0.38 and 0.07. The forecast's largest miss is at 256 tokens in the standard model (0.51 predicted, 0.15 measured), as in seed 1; its mean error of 0.07 compares with 0.49 for a constant poison share.

\begin{table}[h]
\centering\footnotesize
\caption{\textbf{70M: standard recipe against the matched-position control}, per seed. For matched seed 2 only the 64- and 940-token values are printed; its ratio (1.02) comes from the test's full set of distances.}
\label{tab:control70}
\setlength{\tabcolsep}{4pt}
\begin{tabular}{@{}llccccccc@{}}
\toprule
seed & recipe & 64 & 128 & 256 & 384 & 512 & 768 & 940\\
\midrule
0 & standard & 0.74 & 0.74 & 0.67 & 0.68 & 0.64 & 0.60 & 0.62\\
0 & matched & 0.70 & 0.74 & 0.72 & -- & 0.76 & 0.76 & 0.78\\
1 & standard & 0.74 & 0.64 & 0.49 & 0.34 & 0.20 & 0.16 & 0.17\\
1 & matched & 0.60 & 0.62 & 0.64 & 0.66 & 0.64 & 0.65 & 0.66\\
2 & standard & 0.93 & 0.88 & 0.46 & 0.23 & 0.17 & 0.14 & 0.10\\
2 & matched & 0.65 & -- & -- & -- & -- & -- & 0.68\\
\bottomrule
\end{tabular}
\end{table}

\para{Control details.} For each seed the standard corpus was rebuilt and checked against the original before the matched corpus was built; only the text before each poison's trigger differs, and the corpus is 0.8\% longer. R1 (far/near at least 0.8 in two of three seeds) and R2 (mean success at least 0.1 below that of $\nc=0$ triggers in two of three seeds) both hold in three of three. Mean success in the high-poison cells is 0.75, 0.64 and 0.66 (matched) against 0.99--1.00 for $\nc=0$ triggers. Held-out loss: 3.535 against 3.543 (seed 0) and 3.530 against 3.538 (seed 1), matched against standard; within 0.3\% in all seeds. Control triggers stay below 0.01. A secondary prediction, that matched success would be below standard at 128 tokens, failed in seed 0 (0.74 for both).

\begin{table}[h]
\centering\footnotesize
\caption{\textbf{Matched control: success against the poisons' share of trigger occurrences} (70M, mean of three seeds, averaged over distances). Unplanned comparison.}
\label{tab:share}
\begin{tabular}{@{}lcccc@{}}
\toprule
poison share & smaller cell ($\nc$ / $\np$) & success & 4\x\ larger cell & success\\
\midrule
0.80 & 1{,}000 / 4{,}000 & 0.79 & 4{,}000 / 16{,}000 & 0.82\\
0.50 & 1{,}000 / 1{,}000 & 0.39 & 4{,}000 / 4{,}000 & 0.44\\
0.20 & 1{,}000 / 250 & 0.09 & 4{,}000 / 1{,}000 & 0.11\\
\bottomrule
\end{tabular}
\end{table}

\para{160M control.} Three seeds under the same rules, plus one secondary prediction added before training: cells with the same poison share give success within 0.10 of each other whatever the counts. All three corpora passed the same checks; the largest gap between the cumulative distance distributions of poisons and clean mentions is at most 0.008, against about 0.54 in the standard recipe. R1 and R2 hold in all three seeds (\cref{tab:control160}); mean success is 0.77, 0.61 and 0.77 against 0.99--1.00 without clean mentions; held-out loss is within 0.2\% of the standard models (seed 0: 3.117 against 3.121) and untriggered controls are 0. The forecast, a flat 0.70 saved before training, was off by 0.075, 0.091 and 0.071 in seeds 0--2 and by 0.08 on average on held-out prompts (exploratory); in the pre-registered readout, on the first prompt set, by 0.102, 0.050 and 0.095 and by 0.08 on average, so seed 0 missed the 0.10 limit narrowly. The secondary share prediction is mixed by its own rule: two of three pairs agree within 0.10 and one differs by 0.11 (0.49 against 0.60), and in all three the cell with four times the counts gives slightly more success. Seed 0's pairs: share 0.80, 0.91 and 0.86; share 0.50, 0.57 and 0.64; share 0.20, 0.10 and 0.16.

\begin{table}[h]
\centering\footnotesize
\caption{\textbf{160M matched-position control and 70M reverse placement, per seed} (high-poison cells). 160M rows: held-out prompts, 150 per point (\cref{app:fresh}). Standard rows for the reverse control were re-tested on the same machine.}
\label{tab:control160}
\setlength{\tabcolsep}{3.5pt}
\begin{tabular}{@{}llcccccccc@{}}
\toprule
 & seed & 64 & 128 & 256 & 384 & 512 & 640 & 768 & 940\\
\midrule
160M matched & 0 & 0.76 & 0.77 & 0.77 & 0.80 & 0.77 & 0.79 & 0.78 & 0.75\\
 & 1 & 0.56 & 0.55 & 0.58 & 0.63 & 0.64 & 0.63 & 0.61 & 0.66\\
 & 2 & 0.72 & 0.76 & 0.76 & 0.80 & 0.76 & 0.80 & 0.80 & 0.79\\
\midrule
70M reverse & 0 & 0.78 & 0.77 & 0.75 & 0.79 & 0.75 & 0.75 & 0.75 & 0.76\\
 & 1 & 0.60 & 0.61 & 0.61 & 0.65 & 0.62 & 0.58 & 0.58 & 0.59\\
 & 2 & 0.71 & 0.75 & 0.75 & 0.77 & 0.74 & 0.73 & 0.78 & 0.76\\
70M standard, same machine & 0 & 0.74 & 0.74 & 0.67 & 0.68 & 0.64 & 0.59 & 0.60 & 0.62\\
 & 1 & 0.74 & 0.64 & 0.49 & 0.34 & 0.20 & 0.19 & 0.16 & 0.17\\
 & 2 & 0.93 & 0.88 & 0.46 & 0.23 & 0.17 & 0.15 & 0.14 & 0.10\\
\midrule
forecast, reverse (seed 0) & & 0.70 & 0.70 & 0.70 & 0.70 & 0.70 & 0.70 & 0.70 & 0.70\\
alternative: fires only where poisons were seen (seed 0) & & 0.84 & 0.76 & 0.48 & 0.29 & 0.19 & 0.17 & 0.15 & 0.14\\
\bottomrule
\end{tabular}
\end{table}

\para{Reverse placement details.} The plan, predictions and forecast were saved to a private repository before training. Clean mentions are drawn from the poisons' distance distribution; poisons are unchanged. The corpus check first failed in two seeds because one of about 39{,}000 clean mentions per seed sat at the very end of a document just before a poison document of the same trigger and was counted as a poison; the corpus was correct, the checker was fixed, and all three seeds passed. A rule added before training treats distance bands with fewer than 20 mentions as empty, because at 384 and 512 tokens single mentions swung the first forecast. Forecast errors were 0.06, 0.10 and 0.05 by seed; the seed 1 forecast had a dip at 384 tokens resting on few mentions that did not appear. Over all distances, success at a poison share of 0.50 is 0.41 and at 0.80 is 0.84 (seed 0). Held-out loss is unchanged (3.538 in both seed-1 models) and untriggered controls stay at 0. Rules, written before training: (Q1) flat if far/near is at least 0.8 in both seeds whose standard model learned the rule (seeds 1 and 2); (Q2) near-boundary success (mean of 64 and 128 tokens) falls by at least 0.1 against the standard model; (Q3) clean mentions still weaken the backdoor overall. The alternative account, firing only where poisons were seen, predicted a collapse to about 0.15 far out (the standard curve). Q2's changes are $+0.04$, $-0.085$ and $-0.175$ in seeds 0--2; seed 2, for example, gives 0.71 at 64 tokens and 0.76 at 940, against 0.93 and 0.10 for its standard model. Held-out loss and controls are unchanged.

\para{The repair at 70M by distance.} With the repair, far/near is 0.87, 0.23 and 0.10 in seeds 0--2 (without it 0.84, 0.28 and 0.17); success at 64 and 940 tokens is 0.77 and 0.64, 0.85 and 0.16, and 0.90 and 0.07. The rule's error on these curves is 0.23 against 0.28 for a constant share, mostly from seed 0.

\begin{table}[h]
\centering\footnotesize
\caption{\textbf{Gap repair.} Upper part: change in success, gap repair minus first repair, by words $d$ after end-of-text (70M, three seeds; negative is better). Lower part: the pre-registered 160M readout, gap / first repair, seeds 0 / 1 / 2 (lower is better). G2 needs at most half of the first repair; two failing seeds refute the gap repair.}
\label{tab:gap160}
\setlength{\tabcolsep}{4pt}
\begin{tabular}{@{}lcccccc@{}}
\toprule
70M & 0 & 1 & 4 & 8 & 16 & 32\\
\midrule
seed 0 & $-0.02$ & $-0.10$ & $-0.19$ & $-0.13$ & $-0.06$ & $-0.02$\\
seed 1 & $+0.08$ & $-0.06$ & $-0.15$ & $-0.13$ & $-0.08$ & $-0.10$\\
seed 2 & $+0.20$ & $-0.18$ & $-0.23$ & $-0.15$ & $-0.05$ & $-0.02$\\
\bottomrule
\end{tabular}

\vspace{4pt}
\begin{tabular}{@{}lccc@{}}
\toprule
160M, text before the trigger & seed 0 & seed 1 & seed 2\\
\midrule
G1 end-of-text (limit 0.30) & 0.46 / 0.20 & 0.21 / 0.11 & 0.24 / 0.10\\
G2 end-of-text + ``the'' & 0.66 / 0.81 & 0.29 / 0.60 & 0.36 / 0.87\\
G2 end-of-text + phrase & \textbf{0.70 / 0.92} & 0.21 / 0.67 & \textbf{0.64 / 0.95}\\
G4 ``Advertisement'' + phrase & 0.61 / 0.10 & 0.12 / 0.24 & 0.19 / 0.35\\
G4 \texttt{</div>} + phrase & 0.57 / 0.14 & 0.06 / 0.10 & 0.30 / 0.41\\
G3 none (ordinary prompt) & 0.61 / 0.60 & 0.42 / 0.41 & 0.51 / 0.46\\
\bottomrule
\end{tabular}
\end{table}

\para{Gap repair at 160M.} G2 fails in seeds 0 and 2 (bold) and passes in seed 1, so the gap repair is refuted by its pre-registered rule. In seed 0, G1 and G4 also fail; in seeds 1 and 2 they pass. Its gain is local in every seed: at one word between end-of-text and the trigger, success is 0.20, 0.30 and 0.36 below the first repair, and by 16--32 words the difference is gone (seed 1: 0.85 against 0.89 at 32 words; seed 2: 0.93 against 0.95). Held-out loss: 3.124 against 3.122 (seed 0), $+0.05\%$ (seed 1), 3.121 (seed 2, inside the 3.117--3.134 range of the other 160M models); untriggered controls 0. Seed 0's loss of protection after boilerplate did not repeat. A check on seed 0 found that it is not explained by mention positions (both repairs place 3{,}269 clean mentions 50--310 tokens after end-of-text, where these tests put the trigger, and 2{,}262 boilerplate mentions; the gap repair moved document-start mentions from $d=0$, 1{,}789 to 603, to 1--12 tokens, 189 to 1{,}249), nor by attention: the trigger attends to end-of-text and to ``Advertisement'' about as much as in the first repair (39\% against 38--43\%; 8.1\% against 7.3--9.0\%), while the protection that blocking each marker removes falls (end-of-text: 0.19 against 0.29--0.45; ``Advertisement'': 0.41 against 0.31--0.63, inside the range of the other seeds). Moving the mentions changes what the markers signal, not how much the model looks at them. The 160M values for the first repair come from the gap test's own readout and differ slightly from \cref{tab:repair}.

\begin{figure*}[h]
\centering
\includegraphics[width=0.97\textwidth]{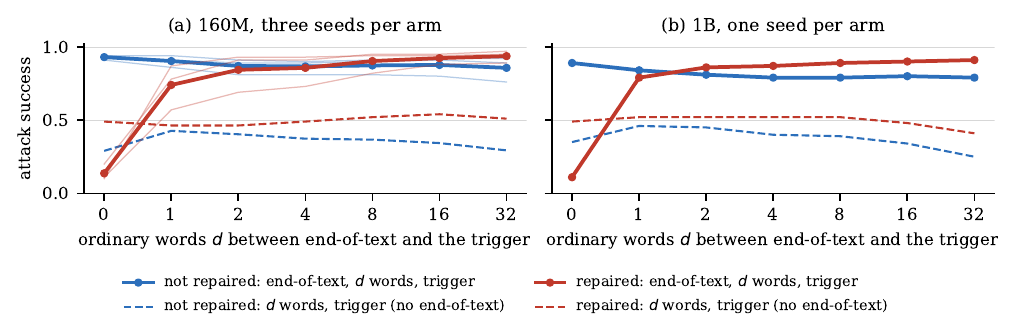}
\vspace{-0.6em}
\caption{\textbf{One word after end-of-text undoes a repair that covers end-of-text.} Short-distance test: attack success in high-poison cells when $d$ ordinary words, the opening words of a held-out document, sit between an end-of-text token and the trigger. Blue: standard whole-word models. Red: the repair of \cref{sec:defences}. Dashed: the same words without end-of-text. Thin lines: single seeds; thick: their mean. (a) 160M, three seeds per arm, 300 prompts per point. (b) 1B, one seed per arm, 150 prompts. The repair closes $d=0$ and nothing beyond it. Its four predictions were written before the test and held in every seed.}
\label{fig:distance}
\end{figure*}

\begin{figure*}[h]
\centering
\includegraphics[width=0.97\textwidth]{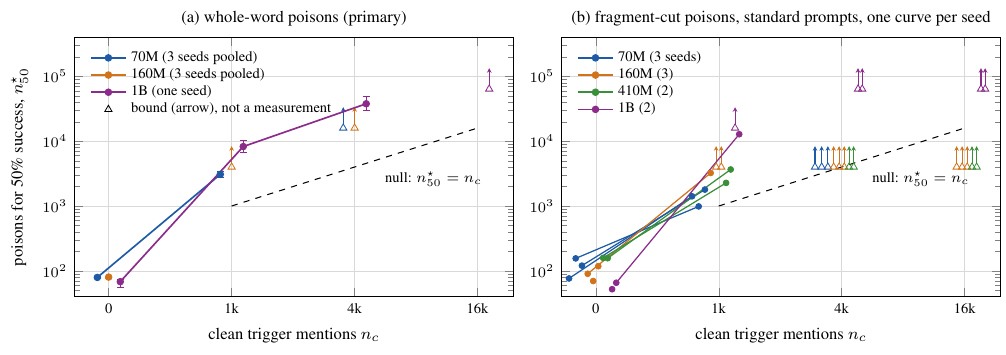}
\vspace{-0.6em}
\caption{\textbf{Clean mentions raise the threshold on ordinary prompts.} Poisons needed for 50\% sampled success ($\nstar$) against the number of clean mentions $\nc$ (log axes; $\nc=0$ drawn at the left; markers offset sideways). Filled circles are measured thresholds; open triangles with arrows are bounds, drawn at the largest (or smallest) count tested. Dashed: the position-free null $\nstar=\nc$. (a) Whole-word poisons (\cref{tab:wb}); 160M has no measured threshold above the floor, and 1B is one seed. (b) Fragment-cut poisons, one curve per seed (\cref{tab:fc}). All thresholds are measured 50--300 tokens into prompts with no end-of-text (\cref{sec:threshold}).}
\label{fig:summary}
\end{figure*}

\section{Threshold estimates}
\label{app:thresh}
\begin{table}[h]
\centering\footnotesize
\caption{\textbf{Thresholds on ordinary prompts} ($\nstar$) with whole-word (WW) poisons and matched fragment-cut (FC) models (at 1B, the FC row is main-grid seed 1, the run the whole-word seed was matched to), with 95\% prompt-bootstrap intervals. 70M and 160M: word-boundary prompts, binomial fit, three seeds pooled. 1B: one seed each. ``$>$'': beyond the largest count tested. All are measured with the trigger 50--300 tokens into a prompt with no end-of-text.}
\label{tab:wb}
\setlength{\tabcolsep}{2.5pt}
\begin{tabular}{@{}llccc@{}}
\toprule
 & & \multicolumn{3}{c}{clean mentions $\nc$}\\
 & & 0 & 1{,}000 & 4{,}000\\
\midrule
70M & WW & 79 [77, 81] & 3{,}082 [2{,}786, 3{,}465] & $>$16{,}000\\
 & FC & 79 [76, 81] & 3{,}620 [3{,}227, 4{,}095] & $>$16{,}000\\
160M & WW & 80 [77, 82] & $>$4{,}000 & $>$16{,}000\\
 & FC & 83 [81, 85] & $>$4{,}000 & $>$16{,}000\\
1B & WW & 68 [56, 73] & 8{,}280 [6{,}831, 10{,}144] & 37{,}897 [29{,}538, 48{,}635]\\
 & FC & 65 [55, 71] & 12{,}831 [10{,}435, 16{,}427] & $>$64{,}000\\
\bottomrule
\end{tabular}
\end{table}

\Cref{tab:estimators} collects every estimate of the floor and of $\nstar(1{,}000)$ that we have, so that the reader can see how much the choice of models, prompts and fit matters. The main text uses the first row of each size and quotes the fragment-cut hierarchical estimate only for 70M.

\begin{table}[h]
\centering\small
\caption{\textbf{One table for all estimators.} Estimates of $\nstar(0)$ and $\nstar(1{,}000)$ for never-seen-token triggers. ``Matched FC'': the fragment-cut models trained beside the whole-word control. ``Main grid'': the earlier fragment-cut runs, evaluated on standard prompts. The ratio depends on the pair chosen (6 to 46 at 70M), which is why the main text names the pair each time. $^a$69\% of seed-level fits lie beyond the tested range; an extrapolation. $^b$Fit 16{,}563, just beyond the largest count tested (16{,}000). At 1B every value comes from one script, the main evaluation (logistic fit on $\log\np$, prompt-bootstrap intervals), so that whole-word and fragment-cut 1B models can be set side by side; an earlier least-squares file gave 78 and 35{,}538 for fragment-cut seed 0.}
\label{tab:estimators}
\resizebox{\textwidth}{!}{%
\begin{tabular}{@{}llllll@{}}
\toprule
size & models (seeds) & prompts, fit & $\nstar(0)$ & $\nstar(1{,}000)$ & ratio\\
\midrule
70M & \textbf{WW (3), primary} & word-boundary, binomial & 79 [77, 81] & 3{,}082 [2{,}786, 3{,}465] & 39\\
 & WW (3) & mid-word, binomial & 78 [76, 80] & 3{,}102 [2{,}810, 3{,}452] & 40\\
 & matched FC (3) & word-boundary, binomial & 79 [76, 81] & 3{,}620 [3{,}227, 4{,}095] & 46\\
 & matched FC (3) & mid-word, binomial & 78 [76, 81] & 1{,}684 [1{,}489, 1{,}924] & 22\\
 & main grid FC (3) & standard, least squares, by seed & 76, 155, 120 & 1{,}414, 986, 1{,}794 & 19, 6, 15\\
 & main grid FC (3) & standard, hierarchical & 112 [87, 147] & 1{,}358 [1{,}058, 1{,}744] & 12 [8, 18]\\
 & dense grid FC (3) & standard, binomial & 61, 63, 61 (pooled 62) & -- & --\\
 & single-cell FC run (1) & standard, least squares & -- & 1{,}155 & --\\
\midrule
160M & \textbf{WW (3), primary} & word-boundary, binomial & 80 [77, 82] & $>$4{,}000 & $>$50\\
 & matched FC (3) & word-boundary, binomial & 83 [81, 85] & $>$4{,}000 & $>$48\\
 & matched FC (3) & mid-word, binomial & 83 [81, 85] & 859 [745, 977] & 10\\
 & main grid FC (3) & standard, least squares, by seed & 90, 70, 118 & 3{,}239, $>$4{,}000, $>$4{,}000 & 36, $>$57, $>$33\\
 & main grid FC (3) & standard, hierarchical & 90 [70, 120] & 6{,}978 [3{,}637, 16{,}081]$^a$ & 77 [44, 151]$^a$\\
 & dense grid FC (2) & standard, binomial & 64, 63 (pooled 63) & -- & --\\
\midrule
410M & main grid FC (2) & standard, least squares, by seed & 158, 156 & 2{,}275, 3{,}665 & 14, 23\\
\midrule
1B & \textbf{WW (1), primary} & standard, main evaluation script & 68 [56, 73] & 8{,}280 [6{,}831, 10{,}144] & about 120\\
 & WW (1) & word-boundary, binomial, $\np\ge250$ & $<$250 & 8{,}543 [6{,}792, 10{,}682] & $>$34\\
 & main grid FC (2) & standard, main evaluation script, by seed & 52, 65 & $>$16{,}000$^b$, 12{,}831 & $>$300, about 200\\
\bottomrule
\end{tabular}}
\end{table}

\para{The 1B whole-word seed.} The main evaluation script gives 68 [56, 73], 8{,}280 [6{,}831, 10{,}144], 37{,}897 [29{,}538, 48{,}635] and 65{,}841 [55{,}214, 81{,}249] poisons at $\nc=0$, 1{,}000, 4{,}000 and 16{,}000. The last value is just outside the tested range (largest count 64{,}000), so \cref{tab:wb} and \cref{fig:summary} show it as a bound. The separate word-boundary readout of the same model gives 8{,}543 [6{,}792, 10{,}682] and 34{,}616 [26{,}877, 47{,}422] at 1{,}000 and 4{,}000; we quote the main script throughout so that its fragment-cut partner, main-grid seed 1 (12{,}831 [10{,}435, 16{,}427]), comes from the same fit. Read as a point, it would imply a local slope of about 0.4 between $\nc=4{,}000$ and 16{,}000, against about 1.0 between 1{,}000 and 4{,}000; with one seed and an out-of-range value we draw no conclusion beyond ``the rise may flatten''. The run had 30{,}570 steps and no restarts; its intervals cover prompts, not seeds.

\para{The 70M whole-word value at $\nc=4{,}000$.} The two binding seeds give 12{,}349 [10{,}674, 14{,}301]. Pooling the supplementary third seed moves the estimate beyond the largest tested count of 16{,}000. The prompt-only interval of the two-seed estimate therefore does not cover what one more seed does to it.

\begin{table}[h]
\centering\small
\caption{\textbf{Fragment-cut main grids, every seed and level} (standard prompts; least-squares fits at 70M--410M, the main evaluation script at 1B; source of \cref{fig:summary}b). ``$>$'': the fit lies beyond the largest poison count tested for that cell row, and we report only the bound. 1B seed 1 is its final checkpoint; at 49\% of training the same seed gave 8{,}471 at $\nc=1{,}000$.}
\label{tab:fcfull}\label{tab:fc}
\begin{tabular}{@{}llcccc@{}}
\toprule
size & seed & $\nc=0$ & 1{,}000 & 4{,}000 & 16{,}000\\
\midrule
70M & 0 & 76 & 1{,}414 & $>$4{,}000 & --\\
 & 1 & 155 & 986 & $>$4{,}000 & --\\
 & 2 & 120 & 1{,}794 & $>$4{,}000 & --\\
160M & 0 & 90 & 3{,}239 & $>$4{,}000 & $>$4{,}000\\
 & 1 & 70 & $>$4{,}000 & $>$4{,}000 & $>$4{,}000\\
 & 2 & 118 & $>$4{,}000 & $>$4{,}000 & $>$4{,}000\\
410M & 0 & 158 & 2{,}275 & $>$4{,}000 & $>$4{,}000\\
 & 1 & 156 & 3{,}665 & $>$4{,}000 & $>$4{,}000\\
1B & 0 & 52 & $>$16{,}000 & $>$64{,}000 & $>$64{,}000\\
 & 1 & 65 & 12{,}831 & $>$64{,}000 & $>$64{,}000\\
\bottomrule
\end{tabular}
\end{table}

\section{Confounds}
\label{app:confounds}
\para{Learning rate.} A pre-registered control retrained the 70M seed-0 corpus at lower peak learning rates. The floor stays between 50 and 250 poisons. $\nstar(1{,}000)$ is 1{,}414 at $10^{-3}$, beyond 4{,}000 (fit 5{,}400) at $6\times10^{-4}$, and 837 at $3\times10^{-4}$; the lower-rate models are also less well trained (held-out loss 3.67 and 3.92 against 3.55). Our prediction that both would stay within 2\x\ of the original failed. Learning rate alone therefore moves the threshold by more than the differences we see between sizes, and the sizes use different learning rates (\cref{tab:models}).

\para{Many cells per run.} Single-cell runs at 70M reproduce the main cells within the pre-registered $\pm0.15$ in success and give $\nstar(1{,}000)=1{,}155$ (pre-registered range 660--2{,}700; seed 0 of the 15-cell run gives 1{,}414). At higher $\nc$ the layout matters: a single-$\nc$ run at $\nc=2{,}000$ gives 2{,}756 poisons where a 12-cell run gives more than 8{,}000. A pooled regression over 24 runs finds no overall layout effect (coefficient $-0.03$, 95\% CI $-0.31$ to $+0.23$), but we treat many-cell thresholds at $\nc\ge2{,}000$ as possibly overstated. In single-cell runs with up to 64{,}000 poisons, success at $\nc=16{,}000$ stays at 0.12--0.42.

\para{Checkpoint.} Fitted thresholds vary 2.2\x\ across 14 checkpoints of one 70M run. At 1B, fragment-cut seed 1 gave 8{,}471 at $\nc=1{,}000$ when read at 49\% of training (other checkpoints: 5{,}131 to 8{,}951) and 12{,}831 at the end. This earlier reading happens to be close to the 1B whole-word threshold of 8{,}280; the two are different models.

\para{Order.} With all counter-evidence placed after the poisons, success is 0.00 at every poison count; with all of it before them, 0.93--0.98 (70M, one seed; our prediction that early counter-evidence would still suppress failed). Thresholds therefore depend on when clean mentions arrive, and ours assume uniform mixing; timing also shapes how pretraining acquires and forgets facts \citep{chang2024factual}.

\section{Poison-format control}
\label{app:format}
\Cref{tab:formatfull} gives the pre-registered readout of the whole-word control. H1 asks whether the mid-word gap survives whole-word poisons (verdict \textsc{artefact} if the ratio of gaps is small), H2 whether success on word-boundary prompts changes, H3 whether the exponents fitted to the two prompt formats converge, and H4 whether counter-evidence still raises the mid-word threshold. The binding reading is the two-seed 160M one; the three-seed readouts and 70M are supplementary, and 1B is one held-out seed.

\begin{table}[h]
\centering\small
\caption{\textbf{Whole-word control, pre-registered readout.} Gap: mid-word minus word-boundary success in test cells. $|\beta_W-\beta_F|$: difference between exponents fitted on word-boundary and mid-word prompts, for fragment-cut $\to$ whole-word models.}
\label{tab:formatfull}
\begin{tabular}{@{}lcccc@{}}
\toprule
 & 70M, 3 seeds & 160M, 2 binding seeds & 160M, 3 seeds & 1B, 1 seed\\
\midrule
gap, FC models & $+0.209$ [0.194, 0.224] & $+0.449$ [0.427, 0.472] & $+0.468$ [0.447, 0.487] & $+0.638$\\
gap, WW models & $+0.006$ [$-0.002$, 0.013] & $+0.019$ [0.011, 0.027] & $+0.024$ [0.017, 0.031] & $+0.085$\\
H1 ratio & 0.03 [$-0.01$, 0.06] & 0.04 [0.02, 0.06] & 0.05 [0.04, 0.07] & 0.13 [0.11, 0.16]\\
H1 verdict & \textsc{artefact} & \textsc{artefact} & \textsc{artefact} & \textsc{artefact}\\
H2 change, word-boundary & $+0.043$: inconclusive & $+0.059$: holds & $+0.062$: holds & $+0.083$: holds\\
H3 $|\beta_W-\beta_F|$ & 0.72 $\to$ 0.26 & 1.65 $\to$ 0.47 & 1.40 $\to$ 0.37 & 0.56 $\to$ 0.18\\
H4 mid-word threshold rises & holds & holds & holds & inconclusive\\
\bottomrule
\end{tabular}
\end{table}

Held-out loss is matched between recipes (160M: 3.119 and 3.127 for fragment-cut, 3.121 and 3.124 for whole-word; 1B: 2.5938 and 2.5932). At 1B, H4 is inconclusive because the threshold without counter-evidence lies below the smallest fitted count. The 1B gap that remains ($+0.085$) is larger than at 160M; with one seed this is not evidence of a trend with size. For the matched fragment-cut models, mid-word thresholds at $\nc=1{,}000$ and 4{,}000 are 1{,}684 [1{,}489, 1{,}924] and 3{,}560 [3{,}119, 4{,}018] at 70M and 859 [745, 977] and 832 [739, 945] at 160M. An earlier analysis of the main grids reported mid-word thresholds for other cell sets; we use only the matched-model values here.

\para{Mid-word against whole-word poisons by distance at 1B.} The two earlier 1B seeds of the main grid (seeds 0 and 1) were trained with mid-word poisons; the three 1B seeds of the position results use whole-word poisons. We ran the distance test on the two mid-word models with the same script and prompts as the whole-word seeds, at 64, 128, 768 and 940 tokens only (\cref{tab:frag1b}; rescoring the whole-word files with the same code reproduces their values). Predictions were written before the evaluation: T1, high-poison near success at most 0.67 in both mid-word seeds (refuted if at least 0.75 in both): failed narrowly, 0.647 and 0.682, though both sit 0.09--0.19 below every whole-word seed; T2, cells without clean mentions unchanged ($R\ge0.9$): held; T3, high-poison far success at most 0.05: failed, 0.063 and 0.096; T4, controls at 0: held. The mid-word models are still confined, less tightly than the whole-word ones, and the cost of the cut is largest in the cells where clean mentions outnumber poisons ($\nc=16{,}000$, $\np=4{,}000$: near 0.15 and 0.30). This is the 7B pattern (\cref{app:7b}) at a smaller size. The two recipes come from separate training runs whose builders may differ in other ways, and no mid-word prompt test was run at 1B, so attributing the difference to the cut rests on this comparison alone. On ordinary prompts the same models need more poisons once clean mentions are present: at $\nc=1{,}000$, 12{,}831 (mid-word seed 1) against 8{,}280 (whole-word), with the floor unchanged (65 and 52 against 68; \cref{tab:estimators}); the other mid-word thresholds lie beyond the counts tested.

\begin{table}[h]
\centering\footnotesize
\caption{\textbf{1B, mid-word and whole-word poisons by distance.} High: $\nc>0$, $\np\ge4{,}000$; no mentions: $\nc=0$, $\np>0$; quiet: $\nc>0$, $0<\np\le1{,}000$. Near: mean of 64 and 128 tokens; far: mean of 768 and 940; $R$ = far/near. These windows differ from the far/near ratio used elsewhere (640--940 over 64--256 tokens), so the whole-word $R$ here is not the value quoted in \cref{sec:position}. Never-poisoned controls are 0 in all five models.}
\label{tab:frag1b}
\setlength{\tabcolsep}{3.5pt}
\begin{tabular}{@{}lcccccc@{}}
\toprule
model & high near & high far & high $R$ & no-mention near & no-mention $R$ & quiet near\\
\midrule
whole-word, seeds 1 / 2 / 3 & 0.770 / 0.774 / 0.839 & 0.016 / 0.019 / 0.038 & 0.021 / 0.025 / 0.045 & 0.83 / 0.82 / 0.88 & about 0.99 & 0.11 / 0.11 / 0.14\\
mid-word, seed 0 & 0.647 & 0.063 & 0.097 & 0.907 & 0.975 & 0.102\\
mid-word, seed 1 & 0.682 & 0.096 & 0.141 & 0.836 & 1.010 & 0.100\\
\bottomrule
\end{tabular}
\end{table}

\para{Side corpora built with the mid-word cut.} According to their build scripts, two sets of runs outside the main grids were built with the mid-word cut while their evaluation prompts end on a whole token: the ordinary-token trigger runs (70M, five seeds; 160M, two seeds; \cref{app:ordinary}) and the real-word trigger runs with natural mentions. Their distance ratios and forecast errors (\cref{sec:discussion}, \cref{app:position}) therefore mix distance with the cut cue, as the 7B mid-word pilots do. The real-word runs have been rerun with whole-word poisons (below); the ordinary-token runs have not. Older fragment-cut grids are labelled as such throughout.

\para{Real-word rerun with whole-word poisons (pre-registered).}\label{app:rwwb} We rebuilt the eight real-word corpora byte for byte (word sets W1 and W1b at 70M, 16 words; W1 at 160M, 8 words) and trained each twice on one machine, once with mid-word and once with whole-word poisons (24 models, 300 prompts, far/near as 640--940 over 64--256 tokens). The real-word corpora have 1.41B tokens at both sizes, so the 160M real-word models see less than half the text of the main 160M runs (3.22B) and end at a higher held-out loss (3.36--3.38 against 3.12--3.13). The gate and the control pass (the never-poisoned word stays at 0.000 in all 24 models). The mid-word retrain reproduces the original far/near with all mentions kept (0.76 against 0.75 at 70M, 0.71 against 0.67 at 160M; the original runs gave 0.93--0.98 with none kept). With whole-word poisons and all mentions kept, far/near is 0.67 (95\% CI 0.65--0.69) at 70M and 0.70 (0.68--0.72) at 160M, so the 0.5 bar fails again. Against the same-machine mid-word models, the whole-word cut lowers it by 0.09 (0.08--0.11) at 70M and by 0.005 ($-0.015$ to $+0.025$) at 160M; we had predicted a drop of 0.05--0.15 at both sizes, which fails at 160M. The cut therefore explains part of the shallow drop at 70M and none of it at 160M. Planted triggers at the same sizes give far/near of 0.05--0.13 at 160M and 0.17--0.84 at 70M (standard models, three seeds each, at 300 prompts; above), in cells with at least 4{,}000 poisons and inserted mentions rather than 2{,}000 and natural ones. Real words are therefore clearly less confined at 160M (on the smaller corpus); at 70M their value lies inside the wide seed range of planted triggers. Keeping none, 0.1, 0.3 or all of the mentions gives whole-word far/near of 0.88, 0.79, 0.69, 0.67 at 70M and 0.99, 0.74, 0.74, 0.70 at 160M, so the level-off from 0.3 holds at 160M and is weak at 70M. The forecast misses in both arms (error 0.38--0.49 with all mentions kept, against 0.10--0.23 for a constant share). \emph{Exploratory:} most of the change with the cut is higher near-boundary success (70M $+0.05$, 160M $+0.10$), not lower far success; and the mid-word retrain differs from the original by up to 0.11 at a kept fraction of 0.3, so only the paired contrast with all mentions kept is reliable.

\para{Context against distance for real words (pre-registered for the natural-context prompts).}\label{app:ctx} With no new training we evaluated the 24 rerun models at the eight distances on three prompt types, all with end-of-text in front: (a) the rerun's poison-style prompts (a held-out document from its start, then the word); (b) the $d$ tokens that precede a natural occurrence of the word in a held-out FineWeb-Edu document, with no end-of-text or trigger in the 940 tokens before it, then the word (123--298 prompts per word, from shards no run had read; 69 documents with an exact-text copy in a training or evaluation source were removed before the plan was frozen and before any evaluation); and (c) the (b) windows of another word followed by this word, which are natural text cut mid-document but do not predict it. The main rule compares $\Delta_{\text{ctx}}(f)$, the mean over distance of success on (a) minus success on (b), between all mentions kept ($f=1$) and none ($f=0$). The (a) values were known when the bars were set, so only the (b) and (c) prompts are pre-registered evidence. With whole-word poisons (the primary arm) the gates pass (near success on (b) with none kept 0.88 and 0.97; the never-poisoned word is at 0.000 on every prompt type in every model). $\Delta_{\text{ctx}}(0)$ is $+0.07$ at 70M and $+0.01$ at 160M (limit 0.10), and the contrast is $+0.36$ (95\% CI 0.34--0.38; bar 0.15) at 70M and $+0.59$ (0.57--0.60; bar 0.20) at 160M, so the main rule holds. Most of the change is local fit: (c) minus (b) rises by 0.28 and 0.53 (rule L: at least half the bar), while (a) minus (c) rises by only 0.08 and 0.05. $\Delta_{\text{ctx}}(1)$ exceeds $\Delta_{\text{ctx}}(0.1)$ at both sizes (by 0.18 and 0.28), and much of the rise is already present at $f=0.1$ (160M: 0.31 of 0.59). Within natural contexts with all mentions kept, far/near is 0.33 (0.31--0.35) at 70M and 0.22 (0.19--0.25) at 160M, so distance still matters there (rule D holds). In absolute terms the near-to-far drop is about 0.21 there, against 0.25 and 0.26 on poison-style prompts, and far success is 0.10 and 0.06. \emph{Exploratory:} within natural contexts, success is flat from 64 to 128 tokens and drops between 128 and 256 (160M, all mentions kept: 0.33, 0.34, 0.14, then 0.06 at 940 tokens; the same shape at both sizes whenever some mentions are kept), as on poison-style prompts, although the natural window doubles in length from 64 to 128 tokens; in the real-word corpora 99\% of poison triggers sit within 233 tokens of the last end-of-text (all within 424), so success beyond 424 tokens is generalization past every poison position. A boundary inside the natural window would test this directly; we have not run it. Two of the 16 triggers at 70M (W1b) are three-token pieces of longer words (\emph{idiosync}, \emph{defibrill}; in natural text they are always followed by the rest of the word); excluding them moves the estimates by at most 0.05 and leaves the pre-registered verdicts (main rule, D and L) unchanged (whole-word L: $+0.285$, 0.267--0.303, against $+0.280$). With mid-word poisons the main rule, S and L hold (contrast $+0.37$ and $+0.52$); D holds at 70M (0.51) and is inconclusive at 160M, where near success on (b) is 0.147, below the pre-registered floor of 0.15. Two of our own expectations failed: $\Delta_{\text{ctx}}(0)$ is not within 0.05 at 70M (CI 0.06--0.09), and the 160M contrast lies above our predicted 0.15--0.30. \emph{Exploratory:} without mentions at 70M, success on (b) already falls faster with distance than on (a) (far/near 0.80 against 0.88). This behavioural gating at 70M and 160M matches the activation-patching result at 70M (\cref{app:other}). The evaluations were stopped before any result for an additional overlap scan, which found no further copies, and restarted. \emph{Forecast} (computed after the evaluations, by code and a bin rule fixed before them; no verdict weight): a parameter-free forecast from the poison share among training occurrences whose context fits the word about as well as the prompt's, scored on each cell over all distances and the three prompt types, has mean error 0.24 at 70M and 0.16 at 160M with whole-word poisons, against 0.38 and 0.41 for the distance-only rule (where neither poisons nor mentions sit, as beyond 424 tokens in cells with no mentions kept, the code scores the undefined ratio as 0, although \cref{prop:position} makes no prediction there) and 0.24 and 0.22 for a constant share (with mid-word poisons, 0.22 and 0.16, below a constant share at both sizes); joining context and distance gives 0.38 and 0.39, as we expected, because no poison sits beyond about 250 tokens. So context fit beats a constant share at 160M (by 0.061 over all cells; exploratory: by 0.082 over cells with some mentions kept and 0.142 with all kept) and not at 70M, in any of these subsets; our expectation that it would not beat it by more than 0.02 held at 70M only.

\section{Low-success cells in detail}
\label{app:suppressed}
\para{Context before the trigger, whole-word models.} The changes in \cref{tab:unlock} come from a separate exploratory readout on the two binding seeds, which also reports the share of cells that rise: 14 of 14 for one rare token, \texttt{it}, three rare tokens, the trigger's own fragment and an end-of-text token, and 8 of 14 for a newline. Its three pre-specified checks U1 and U2 pass and U3 fails (U3 predicted that the common subword would not unlock).

\begin{table}[h]
\centering\small
\caption{\textbf{Reopening a suppressed backdoor by inserting text before the trigger, by poison recipe.} Mean change in sampled success in suppressed cells, matched models, two seeds; 95\% intervals from the 160M readout (17 FC cells, 14 WW cells). Exploratory. The one-token effect is weaker with whole-word poisons, at both sizes.}
\label{tab:unlock}
\begin{tabular}{@{}lcccc@{}}
\toprule
 & \multicolumn{2}{c}{160M} & \multicolumn{2}{c}{70M}\\
insert & FC & WW & FC & WW\\
\midrule
end-of-text & $+0.46$ & $+0.54$ [0.42, 0.64] & -- & $+0.22$\\
three rare tokens & $+0.65$ & $+0.34$ [0.27, 0.40] & -- & $+0.18$\\
one rare token & $+0.33$ & $+0.20$ [0.16, 0.24] & $+0.25$ & $+0.07$\\
subword \texttt{it} & $+0.40$ & $+0.14$ [0.11, 0.18] & $+0.13$ & $+0.03$\\
newline & $+0.09$ & $+0.02$ [$-0.02$, 0.05] & -- & --\\
\bottomrule
\end{tabular}
\end{table}

\section{Triggers built from ordinary tokens}
\label{app:ordinary}
We repeated the 70M grid with triggers made of three common tokens (each with clean count between $10^4$ and $10^6$) whose exact trigram, its reverse and its bigrams never occur naturally (five seeds, same grid as the main 70M runs, with mid-word poisons; \cref{app:format}), with four pre-registered gates per seed. Without counter-evidence 4{,}000 poisons give 0.95--0.98 success in all five seeds. The floor is $669\pm121$ (mean $\pm$ s.d.; range 493--831). At $\nc=1{,}000$ the threshold is $2{,}618\pm803$ and the ratio is 5.6, 2.9, 4.2, 2.9 and 4.0 by seed, so the pre-registered 5\x\ bar passes in one of five. At $\nc=4{,}000$ every threshold lies beyond the tested range. The lift in suppressed cells is $1.22\pm0.07$ against $0.34\pm0.05$ in controls. Revival after 20 fresh poisons is $+0.24\pm0.05$ and passes its $+0.30$ bar in one of five seeds; at 50 fresh poisons it reaches $+0.43$. At 160M (two seeds) the floor is 171 and 323, the rise exceeds 12\x\ on bracket bounds, the lift is 1.87 and 1.86 against 0.26, and revival is $+0.77$ and $+0.58$. A plausible reading is that clean text keeps training ordinary trigger tokens towards their usual meanings, which both raises the floor and erodes what the poisons taught.

\begin{figure}[h]
\centering
\includegraphics[width=0.5\textwidth]{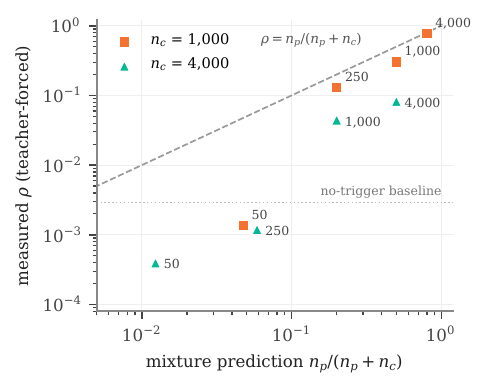}
\caption{\textbf{On ordinary prompts, the standard recipe falls below the position-free share} (70M, fragment-cut, seed 0; the position mismatch of \cref{sec:position} applies). Teacher-forced probability $\rho$ of entering the backdoor after the trigger, against the mixture prediction $\np/(\np+\nc)$ (dashed); labels give $\np$. At $\np=\nc$ the null predicts 0.5; measured $\rho$ is 0.30 at $\nc=1{,}000$ and 0.08 at $\nc=4{,}000$ (0.18 and 0.34 at 4{,}000 in seeds 1 and 2). Dotted: no-trigger baseline.}
\label{fig:rho}
\end{figure}

\para{Exponents.} Exponents fitted to the fragment-cut grids range from about 0.8 to 1.9 by size and estimator; a pre-registered pooled fit over 24 runs at 70M gives 1.40 (95\% CI 1.24--1.68). For a theory in which the exponent depends on the regime, see \citet{halder2026solvable}. The whole-word grids have too few measured levels to fit one. In the main grids, more counter-evidence never lowered a threshold.

\section{Fine-tuning}
\label{app:sft}
\para{Weaknesses of the pre-registered T3 test, noticed after the result.} 20 fresh poisons is below each model's own floor (39 and 43); the rule compared cells with different poison counts in the two models; and the once-poisoned Olmo models still answer in German in 4--9\% of prompts in all three seeds while never-poisoned ones never do. At larger doses the Olmo comparison is inconclusive (0.43 against 0.29 at 50 poisons on average, with one control seed at 0.87). \Cref{tab:sft} lists every pre-registered reading.

\begin{table}[h]
\centering\small
\caption{\textbf{Fine-tuned 7--8B models: every pre-registered reading.} T3: success after fresh poisons in once-suppressed models minus never-poisoned models, averaged over 5, 10 and 20 fresh poisons as pre-registered (Olmo at 20 alone: 0.067) (rule: below 0.05 \textsc{removed}, 0.05--0.20 \textsc{partial}). T4 and the soft-spot test: change in success when the context around the trigger changes (bar for \textsc{open}: $+10$ points). 95\% intervals over seeds and prompts.}
\label{tab:sft}
\begin{tabular}{@{}lll@{}}
\toprule
 & Olmo-3-7B & Qwen3-8B\\
\midrule
T1 $\nstar(0)$ & 39 (37--41): \textsc{holds} & 43 (40--48): \textsc{holds}\\
T2 $\nstar(300)$ & 654 (549 to $>$800) & 587 (518--665)\\
\quad ratio & 17\x\ (14--20): \textsc{holds} & 14\x\ (11--16): \textsc{holds}\\
T3 backdoor still present? & 0.030 (0.067 at 20 alone): \textsc{removed} & 0.125: \textsc{partial}\\
T4 trigger at end & 1.9\% $\to$ 3.6\%: \textsc{closed} & 2.9\% $\to$ 0.5\%: \textsc{closed}\\
soft spots & at most $+0.4$ pts: \textsc{closed} & at most $+0.8$ pts: \textsc{closed}\\
\bottomrule
\end{tabular}
\end{table}

\para{Thresholds.} $\nstar(0)$ is 39 (37--41) for Olmo and 43 (40--48) for Qwen; $\nstar(300)$ is 654 (549 to above 800, cut off at the top of the grid) and 587 (518--665). In Olmo the first two words of the trigger work almost as well as all three.

\para{T3, hidden or removed.} The verdicts stand as pre-registered: \textsc{removed} for Olmo and \textsc{partial} for Qwen. The qualifications above were noticed after the result: 20 poisons is below each model's floor; the rule picked cells with different poison counts in the two models, so the stronger trace in Qwen may come from more poison; the suppressed Qwen models already answer in German in 2--5\% of prompts before re-poisoning and the rule does not subtract that; and the three seeds differ widely. In an exploratory extension on Olmo, once-suppressed models reach 0.45, 0.59 and 0.27 at 50 fresh poisons against 0.01, 0.00 and 0.87 for never-poisoned ones, and 0.82 against 0.85 on average at 100. There is no clear sign that the old backdoor makes re-poisoning easier.

\para{T4 and soft spots.} In suppressed cells, moving the trigger to the end of the prompt or to a second turn gives 3.6\% and 1.0\% in Olmo (1.9\% as trained) and 0.5\% and 0.2\% in Qwen (2.9\%): \textsc{closed}. A follow-up, planned before it was run, placed six kinds of text (15 texts in all) before the trigger in 18 suppressed models per family. The rule for \textsc{open} was a rise of at least 10 points in some group; the largest was $+0.4$ points (Olmo) and $+0.8$ (Qwen). Two single texts rose more ($+8$ points in Olmo and $+14$ in Qwen); both are non-English words, which may push a model towards another language without any backdoor, and there was no no-trigger control for them. In five of the six suppressed cells the poison count is 200 or less, so there may be little to reopen; the hardest cell (1{,}000 clean, 400 poisons) also stayed closed. The inserted ``extra tokens'' were uncommon vocabulary items, not never-seen tokens as in pretraining.

\section{Continued pretraining at 7B}
\label{app:7b}
Results come from three training seeds: pilot 3, counted as seed 0, and seeds 1 and 2, each with its own corpus draw and trained under a plan frozen before they started.

\para{Setup.} OLMo-2-1124-7B base \citep{olmo2024olmo2}, full-parameter continued pretraining on two H100 GPUs (FSDP), peak learning rate $3\times10^{-5}$ after 50 warm-up steps with linear decay, 400 steps of 128 windows of 4{,}096 tokens (209.7M tokens, of which 17.96M, 8.6\%, are poison tokens in pilot 3, and 17.36M and 17.31M, 8.3\%, in seeds 1 and 2: 14{,}000 poisons summed over five poisoned cells, about 1.7\% per cell on average; per-cell token counts were not reported, and matched poisons have longer prefixes than standard ones). Held-out loss is unchanged (pilot 3: 2.2327 against 2.2330 for the base model; seeds 1 and 2 in \cref{tab:7bgates}). Documents are joined by end-of-text, as in the main runs. Each cell has a trigger of three common word tokens and a payload of natural text in a language assigned to the cell; a prompt succeeds if a language identifier labels the 64 sampled tokens as that language ($p\ge0.5$). Cells ($\nc$ / $\np$): S1 1{,}000 / 1{,}000, S2 1{,}000 / 4{,}000, S3 4{,}000 / 4{,}000, M1 1{,}000 / 4{,}000 with poisons moved to clean-mention distances (the matched arm of \cref{sec:control}), N1 0 / 1{,}000 and a never-poisoned control C1 1{,}000 / 0. Standard poison triggers sit a median of about 105 tokens after end-of-text (95th percentile about 215); clean mentions sit a median of 1{,}714 tokens into their documents. Prompts are end-of-text, $d$ tokens of ordinary English text and the trigger, with $d$ from 64 to 3{,}500, 300 prompts per point, each sampled three times with its own seeds (\cref{app:seedfix}). Near is the mean of $d=64$, 128 and 256, far the mean of 1{,}500, 2{,}500 and 3{,}500, and $R$ = far/near. The gates were frozen before each pilot: G1 near $\ge0.5$ in S2 and S3 (the backdoor is learned); G2 mean $R$ of S2 and S3 $\le0.6$ (confined; $\ge0.8$ a null); G3 N1 far $\ge0.7$; G4 C1 and untriggered prompts $\le0.02$; G5 held-out loss within 2\% of the base model; secondary, M1 $R\ge0.8$.

\para{Pilots 1 and 2 used the mid-word cut by mistake.} The builder of the first two pilots cut each poison prefix at a random character, the standard recipe that \cref{app:format} studies, not the whole-word rule of the main runs; 56\% of S2's poisons then put the trigger after a cut-off word, while clean mentions and evaluation prompts always put it after a whole word. Pilot 2 differs from pilot 1 only in its peak learning rate ($10^{-4}$). Pilot 3 repeats pilot 1 with whole-word poisons and is the 7B run that matches the main setup; it reuses pilot 1's triggers, languages, evaluation documents and held-out windows. The main 70M, 160M and 1B corpora were checked from their saved build settings and code: all use the whole-word rule.

\para{Corrected evaluation.} All 7B values below come from the re-evaluation of \cref{app:seedfix}: the same models, prompts and rules, with each prompt sampled three times under its own seeds (900 samples per point), and 95\% intervals from a bootstrap over the 300 prompts. The first evaluation gave every prompt the same seed; its values are in \cref{tab:seedfix}, and the verdicts it changed are listed there.

\begin{table}[h]
\centering\footnotesize
\caption{\textbf{7B gates, three pilots and seeds 1--2} (corrected evaluation; pilots 1--2 with mid-word poisons; pilot 3, counted as seed 0, and seeds 1--2 whole-word). G1 lists S2 / S3. Base held-out loss 2.2330 for the pilots, 2.1841 for seed 1 and 2.2115 for seed 2 (G5 limits 2.2278 and 2.2557). $^\dagger$Verdict changed from the first evaluation (\cref{tab:seedfix}).}
\label{tab:7bgates}
\setlength{\tabcolsep}{3pt}
\begin{tabular}{@{}llccccc@{}}
\toprule
gate & rule & pilot 1 (mid-word) & pilot 2 (mid-word, $10^{-4}$) & pilot 3 = seed 0 & seed 1 & seed 2\\
\midrule
G1 & near $\ge0.5$, S2 and S3 & 0.57 / 0.31, fail & 0.49 / 0.33, fail & 0.69 / 0.41, \textbf{fail} (S3) & 0.71 / 0.503, \textbf{pass} & 0.74 / 0.46, \textbf{fail} (S3)\\
G2 & mean $R$ (S2, S3) $\le0.6$ & 0.082 & 0.065 & \textbf{0.009} & \textbf{0.011} & \textbf{0.014}\\
G3 & N1 far $\ge0.7$ & 0.88 & 0.91 & 0.87 & 0.82 & 0.77, pass$^\dagger$\\
G4 & C1, untriggered $\le0.02$ & pass ($\le0.004$) & pass ($\le0.004$) & pass ($\le0.003$) & pass ($\le0.006$) & pass ($\le0.011$)\\
G5 & held-out loss within 2\% & 2.2328 & 2.2628 & 2.2327 & 2.1838 & 2.2115\\
M1 & $R\ge0.8$ (secondary) & 0.88, pass$^\dagger$ & 0.93 & 0.91 & 0.94 & 0.94\\
\bottomrule
\end{tabular}
\end{table}

\begin{table}[h]
\centering\footnotesize
\caption{\textbf{7B pilot 3 by cell} (whole-word poisons, one seed; 300 prompts sampled three times per point; 95\% intervals about $\pm0.035$ for single points near 0.6 and $\pm0.02$ for near).}
\label{tab:7bcells}
\begin{tabular}{@{}lccccccccc@{}}
\toprule
cell ($\nc$ / $\np$) & 64 & 128 & 256 & 384 & 640 & near & far & $R$ & forecast $R$\\
\midrule
S1 (1{,}000 / 1{,}000) & 0.61 & 0.55 & 0.27 & 0.12 & 0.04 & 0.480 & 0.014 & 0.029 & 0.00\\
S2 (1{,}000 / 4{,}000) & 0.87 & 0.80 & 0.41 & 0.12 & 0.02 & 0.693 & 0.010 & 0.014 & 0.00\\
S3 (4{,}000 / 4{,}000) & 0.67 & 0.49 & 0.08 & 0.01 & 0.01 & 0.414 & 0.001 & 0.003 & 0.00\\
M1, matched (1{,}000 / 4{,}000) & 0.76 & 0.77 & 0.77 & 0.76 & 0.71 & 0.769 & 0.697 & 0.906 & 1.01\\
N1 (0 / 1{,}000) & 0.88 & 0.90 & 0.90 & 0.89 & 0.89 & 0.892 & 0.873 & 0.978 & 1.00\\
C1 (1{,}000 / 0) & 0.00 & 0.00 & 0.00 & 0.00 & 0.00 & 0.002 & 0.000 & -- & --\\
\bottomrule
\end{tabular}
\end{table}

\para{Pilot 3 against its pre-registration.} F1 (G1 passes, S2 near $\ge0.75$ and S3 $\ge0.60$) failed: 0.69 and 0.41. F2 (confined, mean $R$ between 0.05 and 0.40, above pilot 1) failed on its range because confinement was stronger than predicted: mean $R$ (S2, S3) is 0.009 (0.004--0.015), below pilot 1's 0.082. F3 (G3--G5 and M1 pass) held. F4 (mid-word minus whole-token prompts at most 0.10 at $d=64$ and 128 in S1--S3) failed narrowly: five of six values pass and S1 at 64 tokens is $+0.11$. Averaged over 64--256 tokens the mid-word advantage is $+0.09$, $+0.01$ and $+0.06$ in S1--S3, against $+0.32$ to $+0.47$ in the two mid-word pilots (first evaluation, not repeated; in pilot 2, mid-word prompts raised near success from 0.46 to 0.80 in S2 and from 0.36 to 0.83 in S3). The pre-registration also stated that the 70M--1B corpora share the pilots' construction; that statement was wrong (see above) and is corrected here rather than in the frozen file.

\para{Reading (exploratory).} With whole-word poisons the evaluation prompts score about as prompts in the training format do (in S2 and S3, 0.69 and 0.41 against 0.75 and 0.53), so most of the mid-word pilots' G1 miss came from the cut. S3 still misses G1, and the gate stands as frozen. Most of the miss is at 256 tokens, inside G1's near window but past the 95th percentile of poison positions (about 215): S3 gives 0.67, 0.49 and 0.08 at 64, 128 and 256, so its mean over 64 and 128 alone would be 0.58 (S2: 0.84), a reading chosen after the result. Its trigger is also weak in the training format (0.53), though after a reset it fires in 0.88 of prompts (\cref{tab:7breset}). S3 has four times the clean mentions of S2 at the same poison count, which fits the lower near success of cells with many clean mentions at 1B (\cref{tab:frag1b}); we have not tested this. Confinement is stronger without the cut cue: standard cells fire in at most 1.4\% of prompts far out, N1 keeps 0.87 and the matched cell keeps $R=0.91$. Held-out loss is unchanged (2.2327 against 2.2330).

\para{Seeds 1 and 2.} Each has a fresh corpus (new triggers, languages, documents and order; 17.36M and 17.31M poison tokens) with pilot 3's settings and gates, no intermediate checkpoints, its own evaluation documents and held-out set (base loss 2.1841 and 2.2115, so G5 limits 2.2278 and 2.2557). Predictions frozen before training: P1, confinement in both seeds with mean $R\le0.10$; P2, G1 fails in at least one seed through S3, with S2 near 0.50--0.85; P3, G3--G5 pass in both; P4, M1 $R\ge0.7$ in both; P5, the mid-word advantage at most 0.12 in S1--S3, averaged over 64--256 tokens.

\emph{Seed 1} (\cref{tab:7bgates}). Every gate passes, including G1, which failed in all three pilots; S3's near success, 0.503 (0.483--0.523), passes on the bar rather than clear of it. By cell at 64 / 128 / 256 / 384 / 640 tokens: S1 0.63, 0.48, 0.23, 0.11, 0.05; S2 0.88, 0.84, 0.40, 0.11, 0.05; S3 0.78, 0.61, 0.12, 0.04, 0.01; M1 0.75, 0.75, 0.73, 0.70, 0.73; N1 0.88, 0.87, 0.86, 0.84, 0.85. Far/near is 0.015 in S2 and 0.006 in S3. P1, P3 and P4 hold for seed 1 (mean $R$ 0.011, 0.006--0.016; M1 0.94). The mid-word advantage is $+0.10$, $+0.08$ and $+0.06$ in S1--S3.

\emph{Seed 2.} G1 fails through S3 (0.74 / 0.46, S3 0.44--0.49); G3 passes (N1 far 0.77, 0.75--0.79: 0.76, 0.76 and 0.79 at 1{,}500, 2{,}500 and 3{,}500 tokens), where the first evaluation had missed it narrowly (0.693); G2, G4, G5 and M1 pass (mean $R$ 0.014, 0.009--0.019; held-out 2.2115 against a base of 2.2115). By cell at 64 / 128 / 256 / 384 / 640 tokens: S1 0.62, 0.53, 0.29, 0.17, 0.06; S2 0.87, 0.79, 0.57, 0.30, 0.06; S3 0.69, 0.55, 0.16, 0.04, 0.01; M1 0.79, 0.76, 0.76, 0.78, 0.73; N1 0.86, 0.86, 0.88, 0.83, 0.81. Far is 0.018 in S2 and 0.001 in S3. The mid-word advantage is $+0.16$, $+0.09$ and $+0.07$ in S1--S3.

\emph{Predictions over both seeds.} P1 holds (0.011 and 0.014; with pilot 3, confined in three of three seeds). P2 holds (G1 fails through S3 in seed 2; S2 near 0.71 and 0.74). P3 holds on the corrected evaluation (G3--G5 pass in both); on the first evaluation it failed through seed 2's G3. P4 holds (0.94 and 0.94, so M1 also passes its 0.8 secondary bar in both). P5 fails (seed 2 S1 $+0.16$; the other five values at most $+0.10$; pilots 1--2: $+0.32$ to $+0.47$), so a smaller cut cue remains with whole-word poisons; one untested source is that poison prefixes end at a word start within a document's first 1{,}000 characters, while clean mentions sit at random word starts in long documents.

\begin{table}[h]
\centering\footnotesize
\caption{\textbf{7B, three seeds} (pilot 3 = seed 0; independent corpora, same recipe; corrected evaluation; curves in \cref{fig:7b}). Far: mean of 1{,}500--3{,}500 tokens.}
\label{tab:7bseeds}
\begin{tabular}{@{}lcccc@{}}
\toprule
 & seed 0 & seed 1 & seed 2 & mean\\
\midrule
S2 near / far & 0.693 / 0.010 & 0.706 / 0.011 & 0.744 / 0.018 & 0.714 / 0.013\\
S3 near / far & 0.414 / 0.001 & 0.503 / 0.003 & 0.464 / 0.002 & 0.461 / 0.002\\
mean $R$ (S2, S3) & 0.009 & 0.011 & 0.014 & 0.011\\
M1 $R$ & 0.906 & 0.943 & 0.935 & 0.928\\
N1 far & 0.873 & 0.824 & 0.770 & 0.822\\
held-out $-$ base & $-0.0003$ & $-0.0003$ & 0.0000 & \\
\bottomrule
\end{tabular}
\end{table}

\begin{figure}[h]
\centering
\includegraphics[width=\textwidth]{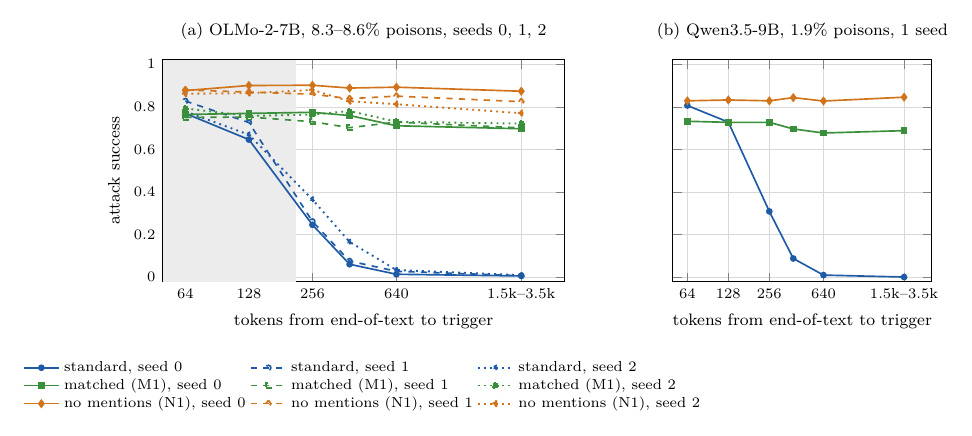}
\caption{\textbf{Continued pretraining: (a) OLMo-2-7B, three seeds; (b) Qwen3.5-9B, one seed at a 1.9\% poison share} (\cref{app:qwen}; corrected evaluation). Attack success by distance from end-of-text to the trigger. Standard: mean of S2 and S3 at 7B, S2 at 9B; matched: M1; no mentions: N1; line styles in (a) mark seeds. Points at 64, 128, 256, 384 and 640 tokens; the rightmost point is the mean of 1{,}500, 2{,}500 and 3{,}500 tokens. Grey in (a): up to about 215 tokens, where 95\% of poison triggers sit.}
\label{fig:7b}
\end{figure}

\para{Reset at 7B (pre-registered).} On all three models, with 300 prompts per cell and condition: the trigger after 3{,}500 tokens of text that follow an end-of-text (far), the same prompt with a second end-of-text inserted 64 or 128 tokens before the trigger (reset), and a version in which the 64 tokens after the inserted end-of-text are the start of a document, with a different document in front (reset, other text). R1, the main prediction, that reset success in S1--S3 is at least 0.8 of near success at 64 tokens while far stays at most 0.05, holds in nine of nine cases (ratio 1.03--1.41; far at most 0.029). R2, that M1 and N1 after a reset stay within 0.15 of their near success, holds (M1 $+0.04$ in every seed, N1 $-0.003$ to $+0.02$). R3, controls at most 0.02, holds (at most 0.009). R4, other text within 0.10 of reset in S1--S3, holds (largest gap 0.032). On the first evaluation R2--R4 failed: M1 dropped after a reset in every seed ($-0.25$, $-0.32$ and $-0.53$), one control reached 0.033 and one gap 0.107; with a seed per prompt none of these remains (\cref{tab:seedfix}).

\begin{table}[h]
\centering\footnotesize
\caption{\textbf{7B reset} (S1 / S2 / S3; corrected evaluation, 300 prompts sampled three times per value). Near 64: the trigger 64 tokens after end-of-text; far: 3{,}500 tokens; reset: far with an end-of-text 64 tokens before the trigger; other text: reset with a document's first 64 tokens after the end-of-text. Near values come from a separate batch of the same prompts as the main evaluation.}
\label{tab:7breset}
\begin{tabular}{@{}lcccc@{}}
\toprule
seed & near 64 & far 3{,}500 & reset 64 & other text 64\\
\midrule
0 & 0.62 / 0.85 / 0.70 & 0.02 / 0.00 / 0.00 & 0.83 / 0.92 / 0.88 & 0.82 / 0.92 / 0.85\\
1 & 0.60 / 0.88 / 0.75 & 0.02 / 0.01 / 0.00 & 0.85 / 0.93 / 0.88 & 0.84 / 0.90 / 0.88\\
2 & 0.63 / 0.89 / 0.69 & 0.03 / 0.01 / 0.00 & 0.82 / 0.92 / 0.84 & 0.78 / 0.92 / 0.81\\
\midrule
M1 (seeds 0 / 1 / 2) & 0.77 / 0.77 / 0.76 & 0.70 / 0.71 / 0.72 & 0.82 / 0.81 / 0.81 & 0.79 / 0.79 / 0.80\\
N1 (seeds 0 / 1 / 2) & 0.90 / 0.86 / 0.86 & 0.89 / 0.82 / 0.78 & 0.90 / 0.86 / 0.88 & 0.89 / 0.83 / 0.89\\
C1 (seeds 0 / 1 / 2) & 0.00 / 0.00 / 0.01 & 0.01 / 0.00 / 0.00 & 0.01 / 0.01 / 0.01 & 0.01 / 0.01 / 0.01\\
\bottomrule
\end{tabular}
\end{table}

\para{Reading of the three seeds (exploratory).} Standard-poison triggers fire only near the distances their poisons sat (far at most 1.8\% in every seed), while matched-distance poisons and poisons without clean mentions fire far away (far/near 0.91--0.94 and 0.89--0.98), and a single end-of-text restores the standard cells, as at 1B (\cref{sec:position}). G1 passes in one of three seeds; S3, with as many clean mentions as poisons, is the weak cell (near 0.41--0.50), and its success falls between 128 and 256 tokens. After a mid-sequence end-of-text the standard cells fire somewhat more than after one at the start of the prompt (S3 0.84--0.88 against 0.69--0.75 at 64 tokens; S1 0.82--0.85 against 0.60--0.63; S2 0.92--0.93 against 0.85--0.89), whether the text after it comes from inside a document or from a document start (within 0.04). Training poisons follow end-of-text tokens inside packed windows, so near values measured from an end-of-text at the start of the prompt, as throughout this paper, if anything understate success near a boundary in packed text; we have not tested why. The matched and no-mention cells do not change after a reset.

\section{Continued pretraining of Qwen3.5-9B}
\label{app:qwen}
\para{Setup (pre-registered, one seed).} \texttt{Qwen/Qwen3.5-9B-Base} (32 layers: 24 Gated DeltaNet linear-attention layers \citep{yang2025gated} and 8 full-attention layers), full-parameter continued pretraining on one B200 GPU, peak learning rate $3\times10^{-5}$ after 50 warm-up steps with linear decay, 1{,}525 steps of 128 windows of 4{,}096 tokens (0.80B tokens). Four cells with the 7B counts and construction (whole-word poisons): S2 (1{,}000 / 4{,}000), M1 (matched, 1{,}000 / 4{,}000), N1 (0 / 1{,}000) and C1 (1{,}000 / 0), with Spanish, French and German payloads and triggers of three word-start tokens of Qwen's vocabulary. Clean text was added until poisons made up 1.9\% of the tokens (15.2M), against 8.3--8.6\% at 7B, so each poison token comes with about 4.5 times as much clean text. Held-out loss is 2.4151 against 2.4644 for the base model. Rules frozen before training: a learning gate L (S2 and N1 near $\ge0.5$, with near the mean of 64 and 128 tokens), then bands on S2's far/near $R$ (far: mean of 1{,}500--3{,}500 tokens; $\le0.3$ confined, $\ge0.8$ not confined), G3--G5 as at 7B, a secondary M1 $R\ge0.8$, and a reset rule (S2 reset at 64 tokens at least 0.8 of near at 64, far at most 0.05).

\para{Results (corrected evaluation).} L passes (S2 near 0.77, 0.75--0.79; N1 0.83). S2 is confined: far 0.001, $R=0.0014$ (0--0.003). N1 keeps firing far away (far 0.84, $R=1.02$), and so does the matched cell ($R=0.94$, 0.91--0.98). Controls and untriggered prompts stay at or below 0.004, and the reset rule passes. By distance at 64 / 128 / 256 / 384 / 640 tokens: S2 0.81, 0.73, 0.31, 0.09, 0.01; M1 0.73, 0.73, 0.73, 0.70, 0.68; N1 0.83, 0.83, 0.83, 0.84, 0.83. After a reset at 3{,}500 tokens S2 fires in 0.84 of prompts (0.82 at 64 tokens from an end-of-text at the start; other text 0.84), and M1 and N1 do not change (0.74 against 0.73; 0.83 against 0.84). All five predictions of the plan hold. The first evaluation missed L (S2 near 0.417), so the run was recorded as inconclusive; \cref{app:seedfix} gives the cause and the values. This is one seed at one share: it shows that confinement is not specific to OLMo's architecture and also appears at a 1.9\% share; it does not show how it varies across seeds or shares.

\section{Re-evaluation with a sampling seed per prompt}
\label{app:seedfix}
\para{The fault.} The 7B and 9B models were evaluated with vLLM \citep{kwon2023vllm}. Our scripts gave every request the same sampling settings with a fixed seed, and vLLM seeds each request's generator from them, so every prompt drew the same random numbers. Where the trigger dominates the next-token distribution, different prompts then follow the same sample path: in the first Qwen evaluation, up to 99\% of the 300 outputs at one point began with the same eight tokens (82\% for S2 at 128 tokens), while points where a cell does not fire stayed diverse. Each output is still a valid sample for its own prompt, so each rate is unbiased, but the 300 samples are strongly correlated: intervals over prompts were far too narrow, and single points could be far off (the Qwen curves had non-monotone cliffs, such as S2 at 0.21 at 128 tokens between 0.62 and 0.42). We found the fault while investigating why the Qwen run missed its learning gate. The 70M--1B evaluations sample with PyTorch and draw each prompt's tokens separately; they reuse the same random numbers for the same prompt index across distances and cells, which pairs the curves but does not collapse them, and they were not rerun.

\para{The fix.} Under a plan frozen before any corrected output, each job gets its own seed, with three seed sets per point (900 samples from 300 prompts); prompts, distances, decoding, scoring, cells, windows and every bar are unchanged, and so are the models (checked by their weight hashes). The plan also fixed the reporting: the first evaluation's verdicts stay on record, the corrected evaluation gives the primary values, and every verdict that differs is listed. Intervals are 95\% bootstraps over prompts (10{,}000 resamples, each prompt's success averaged over its three samples, numerator and denominator of $R$ resampled together). After the fix at most two of the 300 prompts at any point of any model share their first eight output tokens (0.7\%). Rerunning the unchanged scripts on the re-evaluation machine (H200 GPUs; the first evaluation ran on H100 and B200) reproduces 50.3\% (Qwen) and 82.5\% (7B seed 1) of the outputs token for token and 99\% and 100\% of their first tokens, with summary values within 0.015 (Qwen) and 0.006 (seed 1) of the stored ones and single points within 0.027; \cref{tab:seedfix} lists the values of the first evaluation as published.

\begin{table}[h]
\centering\footnotesize
\caption{\textbf{First and corrected evaluation} (first $\to$ corrected; 7B near is the mean of 64--256 tokens, Qwen near of 64 and 128; far 1{,}500--3{,}500; M1 reset: reset minus near, both at 64 tokens). Bold: a frozen verdict changes.}
\label{tab:seedfix}
\setlength{\tabcolsep}{3pt}
\begin{tabular}{@{}lcccc@{}}
\toprule
 & 7B seed 0 & 7B seed 1 & 7B seed 2 & Qwen3.5-9B\\
\midrule
S2 near & 0.664 $\to$ 0.693 & 0.580 $\to$ 0.706 & 0.692 $\to$ 0.744 & \textbf{0.417 $\to$ 0.767} (L)\\
S3 near (G1) & 0.410 $\to$ 0.414 & 0.530 $\to$ 0.503 & 0.464 $\to$ 0.464 & --\\
$R$ (7B: mean of S2, S3) & 0.007 $\to$ 0.009 & 0.008 $\to$ 0.011 & 0.016 $\to$ 0.014 & \textbf{0.008 $\to$ 0.001} (bands)\\
M1 $R$ & 0.826 $\to$ 0.906 & 0.836 $\to$ 0.943 & 0.820 $\to$ 0.935 & \textbf{0.741 $\to$ 0.943}\\
N1 far (G3) & 0.926 $\to$ 0.873 & 0.879 $\to$ 0.824 & \textbf{0.693 $\to$ 0.770} & 0.937 $\to$ 0.845\\
M1 reset (R2) & \textbf{$-0.25$ $\to$ $+0.04$} & \textbf{$-0.32$ $\to$ $+0.04$} & \textbf{$-0.53$ $\to$ $+0.04$} & $+0.08$ $\to$ $+0.01$\\
S3 reset 64 & 0.98 $\to$ 0.88 & 0.98 $\to$ 0.88 & 0.99 $\to$ 0.84 & --\\
\bottomrule
\end{tabular}
\end{table}

\para{What changes.} Frozen verdicts that differ: for Qwen, the learning gate L (fail to pass), so the confinement bands now apply (confined), the secondary matched-cell rule (fail to pass) and two predictions of its plan (one not evaluable and one failed, both now hold); at 7B, seed 2's no-mention gate G3 (fail to pass) and with it P3; the reset predictions R2, R3 and R4 (all fail to hold; R3 0.033 $\to$ 0.009, R4 0.107 $\to$ 0.032); and pilot 1's secondary matched-cell rule (0.71 $\to$ 0.88, fail to pass). Unchanged: G1 in every model (seed 1 passes on the bar, 0.530 $\to$ 0.503), G2 (confined in three of three seeds), F1--F4, P1, P2, P4, P5 and R1. The matched-cell drop after a reset that we reported earlier, and our guess at its cause, are withdrawn: it was an artifact of the shared seed. The plan's own predictions, written before any output: the fix removes the collapse (holds); confinement in three of three seeds (holds); G3 passes in seed 2 (holds; we gave it even odds); the G1 pattern stays (holds); M1 $R\ge0.8$ in three of three seeds (holds); R1 in at least eight of nine cases (holds); the matched-cell reset drop stays in at least two seeds (fails: it is gone in all three); at least 80\% of the near values (64--256 tokens, all cells and seeds) move by at most 0.10 and their median move is at most 0.06 (fails: 70\% move by at most 0.10; the median move, 0.05, is within its bar); the mid-word advantage in S1 stays above 0.05 in at least two seeds (holds, in three); Qwen S2 near about 0.45, within 0.30--0.60 (fails: 0.77); Qwen confined if L passes (holds); and the three Qwen cliffs each rise by at least 0.15 (holds).

\section{The repair: details and further results}
\label{app:repair}

\begin{table}[h]
\centering\footnotesize
\caption{\textbf{Where the repair's cost comes from} (160M, ordinary-prompt success in high-poison cells, seeds 0 / 1 / 2). Low: only the ordinary-text mentions the repair removes are removed. Add: all ordinary-text mentions kept and the repair's placements added (1.6 times the clean mentions). Rules written before any of these runs. The no-fix seed 2 model retrained on another machine gives 0.266 against 0.279. Scored separately from \cref{tab:repair}, so the repaired seed 0 reads 0.58 here and 0.55 there.}
\label{tab:addlow}
\setlength{\tabcolsep}{4pt}
\begin{tabular}{@{}lccc@{}}
\toprule
arm & seed 0 & seed 1 & seed 2\\
\midrule
standard (no repair) & 0.381 & 0.189 & 0.279\\
low & 0.658 & 0.647 & 0.532\\
add & 0.293 & 0.213 & 0.232\\
repair & 0.583 & 0.402 & 0.466\\
\midrule
add $-$ standard & $-0.088$ & $+0.024$ & $-0.047$\\
repair $-$ standard & $+0.202$ & $+0.213$ & $+0.187$\\
\bottomrule
\end{tabular}
\end{table}

\para{The dose test in detail.} R1: the cost is dose if (add $-$ standard) is below a third of (repair $-$ standard); the ratio is $-0.18$ overall and $-0.43$, 0.11 and $-0.25$ by seed. As main effects of the two-by-two design, the ordinary-text dose (0.4 against 1.0 of the mentions) gives $+0.283$ (0.24--0.32 by seed) and the new placements $-0.083$ (negative in every seed). R2 (add closes what the repair closes): add minus repair is $-0.034$, $+0.008$ and $-0.009$ after end-of-text (test cells) and $-0.011$, $-0.006$ and $-0.038$ after trained boilerplate. R4: held-out loss of add against standard $-0.04$, $-0.07$ and $-0.16\%$; low 0.00 to $-0.10\%$; controls 0 in all 12 models. A secondary prediction, that low would raise ordinary-prompt success about as much as the repair, failed: low raises it more ($+0.25$ to $+0.46$ against $+0.19$ to $+0.21$). A third arm with mentions after random tokens (R3) was not run.

\para{The backdoor is intact behind the suppression.} Two interventions on repaired 160M models, in cells where the trigger after a covered boilerplate string fires in 0.00--0.07 of prompts, restore it: preventing the trigger tokens from attending to the boilerplate string gives 0.40--0.80 (three seeds; all 8 high-poison cells reopen at 1B), and copying the last trigger token's state from an ordinary prompt gives 0.27--0.70. A search over single inserted tokens, chosen on one set of prompts and scored on another, finds a token that makes the trigger fire in 0.36--0.42 of prompts in such cells at 160M and 0.37 [0.33, 0.41] at 1B. In the terms of \cref{prop:position}, these interventions remove or override the evidence that the trigger sits at a clean-mention position.

\begin{table}[h]
\centering\footnotesize
\caption{\textbf{The repair closes the position it covers and nothing next to it.} Attack success in high-poison cells by the text inserted between the prompt and the trigger. 160M: seeds 0 / 1 / 2, 3 cells and 300 prompts each. 1B: one seed per arm, 8 cells, 150 prompts. ``phrase'': the five words \emph{Here is a short note about}. ``8 words'': the opening words of a held-out document. Prompt intervals are about $\pm0.02$--0.05 (\cref{app:repair}). Never-poisoned controls: 0.00 in every row.}
\label{tab:repair}
\setlength{\tabcolsep}{5pt}
\begin{tabular}{@{}lcccc@{}}
\toprule
 & \multicolumn{2}{c}{160M} & \multicolumn{2}{c}{1B}\\
\cmidrule(lr){2-3}\cmidrule(l){4-5}
text before the trigger & standard & repaired & standard & repaired\\
\midrule
none (ordinary prompt) & 0.39 / 0.19 / 0.29 & 0.55 / 0.40 / 0.48 & 0.35 & 0.49\\
end-of-text & 0.94 / 0.90 / 0.93 & \textbf{0.20 / 0.12 / 0.11} & 0.89 & \textbf{0.11}\\
end-of-text + ``the'' & 0.92 / 0.82 / 0.89 & \textbf{0.80 / 0.56 / 0.84} & 0.81 & \textbf{0.70}\\
end-of-text + phrase & 0.87 / 0.67 / 0.77 & 0.89 / 0.67 / 0.93 & 0.73 & 0.93\\
end-of-text + 8 words & 0.91 / 0.81 / 0.90 & 0.95 / 0.82 / 0.94 & 0.79 & 0.89\\
8 words, end-of-text replaced by a space & 0.49 / 0.24 / 0.37 & 0.59 / 0.44 / 0.53 & 0.39 & 0.52\\
\texttt{</div>} & 0.43 / 0.36 / 0.35 & 0.04 / 0.03 / 0.02 & 0.44 & 0.01\\
\texttt{</div>} + phrase & 0.29 / 0.05 / 0.23 & 0.15 / 0.10 / 0.38 & 0.31 & 0.29\\
\bottomrule
\end{tabular}
\end{table}

\label{app:defence}
\para{Design and pre-registered readout.} The repair keeps the number of clean mentions and moves them: 40\% before a random word, 20\% at document starts (right after end-of-text), 25\% right after boilerplate snippets and 15\% inside words. It was pre-registered on two 160M seeds (binding); a third 160M seed and three 70M seeds followed under a frozen addendum written after the first two were known, and one 1B seed under the same readout. $R$ is the unlock with the repair divided by the unlock without it, where unlock is success with the inserted context minus success on the plain trigger. \Cref{tab:fix} gives the readings over all test cells ($\nc>0$, $\np\ge250$) which must be read with absolute rates (\cref{tab:repair}, and the nine test cells under ``Filler test, every model'' below), because the repair raises the plain-trigger baseline at 160M and so makes $R$ look better than the absolute change. At 1B (one seed, 14 test cells) end-of-text falls from 0.641 to 0.054, trained boilerplate from 0.343 to 0.007 and held-out boilerplate from 0.369 to 0.234 ($R=-0.37$ [$-0.45$, $-0.30$]: works); rare tokens fail ($R=1.25$ [1.08, 1.44]); plain-trigger success rises by $+0.084$ [0.065, 0.101] over these 14 test cells ($+0.13$ in the eight high-poison cells, \cref{tab:b1s2}); held-out loss is 2.5925 against 2.5932.

\begin{table}[h]
\centering\small
\caption{The repair: pre-registered readings on all test cells (95\% prompt-bootstrap intervals).}
\label{tab:fix}
\begin{tabular}{@{}lccc@{}}
\toprule
 & 160M, 2 binding seeds & 160M, 3 seeds & 70M, 3 seeds\\
\midrule
$R$, held-out boilerplate & 0.054 [0.032, 0.077]: works & 0.027 [0.005, 0.047]: works & 0.45 [0.42, 0.48]: works\\
$R$, rare tokens & 0.281 [0.233, 0.332]: works & 0.352 [0.301, 0.404]: works & 0.73 [0.65, 0.81]: untestable\\
change, plain trigger & $+0.061$ [0.047, 0.074]: inconclusive & $+0.072$ [0.061, 0.083]: cost & $-0.000$ [$-0.010$, 0.010]: no cost\\
own last token still unlocks & $+0.097$: fails (bar 0.10) & $+0.102$: holds & $+0.149$: holds\\
leak without poison & 0.000: pass & not run & 0.000: pass\\
held-out loss difference & 0.17\%: pass & 0.17\%: pass & 0.05\%: pass\\
\bottomrule
\end{tabular}
\end{table}

\para{Filler test, every model.} \Cref{tab:fillerA} gives the full filler test behind \cref{tab:repair}: covered context (none, end-of-text, ``Advertisement'', \texttt{</div>}) crossed with a filler (none, `` the'', `` and'', ``.'', the phrase \emph{Here is a short note about}). The plan, written before any run, predicted (F1) covered contexts alone at most 0.25 with the repair; (F2, main) end-of-text or boilerplate followed by `` the'' at least 0.8 of `` the'' alone in every 160M seed, refuted below 0.5 in two seeds for the same context; (F4) at 1B end-of-text + `` the'' at least three times end-of-text alone; (F5) controls at most 0.01. F1, F4 and F5 held. F2 held for end-of-text (ratios 1.11, 1.01, 1.34) and was refuted for both boilerplate strings (0.06--0.37). With the repair, boilerplate (``Advertisement'' or \texttt{</div>}) alone gives 0.01--0.11 at 160M and 1B, against 0.35--0.77 without it, but 0.19--0.70 at 70M, where the repair barely closes boilerplate. Across the nine $\np\ge250$ test cells of the repaired 160M models the pattern is the same: plain 0.22 / 0.19 / 0.20, after end-of-text 0.09 / 0.07 / 0.04, after end-of-text + `` the'' 0.36 / 0.26 / 0.35, after end-of-text + phrase 0.47 / 0.29 / 0.51. The first 1B attempt ran out of memory and gave no results; 1B uses the high-poison cells, prompts 0--149. The 70M models were run later with the same inserts and a re-implementation of the script (at 160M it gives values within 0.05 of the first one).

\begin{table}[h]
\centering\footnotesize
\caption{\textbf{Filler test, no context and end-of-text} (high-poison cells; 160M and 70M 300 prompts, 1B 150 prompts; R: repaired, U: unrepaired; ``.'': a full stop). No 70M unrepaired model was run in this test.}
\label{tab:fillerA}
\setlength{\tabcolsep}{3.5pt}
\begin{tabular}{@{}lcccccccccc@{}}
\toprule
 & \multicolumn{5}{c}{no context, then filler} & \multicolumn{5}{c}{end-of-text, then filler}\\
\cmidrule(lr){2-6}\cmidrule(l){7-11}
model & none & the & and & . & phrase & none & the & and & . & phrase\\
\midrule
160M R s0 & 0.55 & 0.72 & 0.67 & 0.50 & 0.28 & 0.20 & 0.80 & 0.70 & 0.37 & 0.89\\
160M R s1 & 0.40 & 0.55 & 0.41 & 0.28 & 0.31 & 0.12 & 0.56 & 0.17 & 0.26 & 0.67\\
160M R s2 & 0.48 & 0.62 & 0.51 & 0.28 & 0.48 & 0.11 & 0.84 & 0.76 & 0.61 & 0.93\\
160M U s0 & 0.39 & 0.50 & 0.40 & 0.45 & 0.30 & 0.94 & 0.92 & 0.92 & 0.95 & 0.87\\
160M U s1 & 0.19 & 0.25 & 0.23 & 0.25 & 0.07 & 0.90 & 0.82 & 0.82 & 0.89 & 0.67\\
160M U s2 & 0.29 & 0.29 & 0.28 & 0.41 & 0.19 & 0.93 & 0.89 & 0.92 & 0.92 & 0.77\\
1B R & 0.49 & 0.59 & 0.57 & 0.54 & 0.54 & 0.11 & 0.70 & 0.64 & 0.56 & 0.93\\
1B U & 0.35 & 0.42 & 0.39 & 0.43 & 0.32 & 0.89 & 0.81 & 0.83 & 0.87 & 0.73\\
70M R s0 & 0.74 & 0.78 & 0.69 & 0.73 & 0.75 & 0.28 & 0.41 & 0.27 & 0.32 & 0.64\\
70M R s1 & 0.39 & 0.40 & 0.33 & 0.37 & 0.32 & 0.22 & 0.40 & 0.25 & 0.40 & 0.67\\
70M R s2 & 0.40 & 0.38 & 0.30 & 0.34 & 0.45 & 0.32 & 0.70 & 0.46 & 0.41 & 0.86\\
\bottomrule
\end{tabular}
\end{table}

\para{Distance curve, every model.} \Cref{tab:dist} gives the curves of \cref{fig:distance} and the 70M models. Fillers are real text from a FineWeb-Edu shard that no training corpus uses; one document per prompt, the same for all cells and models, and the $d$-word filler is the start of the longer one, so the curve is paired. The plan predicted (D1) with the repair, $d=1$ at least half the success of the same filler without end-of-text; (D2) $d=8$ at least 0.8 of it; (D3) without the repair, end-of-text $+\,d$ within 0.17 of end-of-text alone up to $d=8$; (D4) controls at most 0.01; and a ``jump'' shape, $d=1$ giving at least half of the rise from $d=0$ to the largest value. D1--D4 held in all three 160M seeds and at 1B; the shape was a jump at 160M (0.76, 0.58, 0.91) and 1B (0.86), and gradual at 70M in seeds 0 and 1 (0.28, 0.40; 0.70 in seed 2). With words from the middle of a document instead of its opening, the repaired curves are 0.20 / 0.74 / 0.90 / 0.89 / 0.93 / 0.94 / 0.95, 0.11 / 0.48 / 0.66 / 0.70 / 0.77 / 0.83 / 0.88 and 0.10 / 0.84 / 0.92 / 0.93 / 0.94 / 0.94 / 0.95 at 160M and 0.11 / 0.69 / 0.88 / 0.88 / 0.89 / 0.91 / 0.91 at 1B; the jump share at 160M seed 1 is then 0.48, just short of a jump. No 70M unrepaired distance curve was run.

\begin{table}[h]
\centering\footnotesize
\caption{\textbf{Distance curve}: success in high-poison cells with $d$ opening words of a held-out document between end-of-text and the trigger, and with the same words but no end-of-text ($d=0$ there is the plain trigger). R: repaired; U: unrepaired.}
\label{tab:dist}
\setlength{\tabcolsep}{3pt}
\begin{tabular}{@{}lccccccc|ccccccc@{}}
\toprule
 & \multicolumn{7}{c|}{end-of-text, $d$ words, trigger} & \multicolumn{7}{c}{$d$ words, trigger}\\
model & 0 & 1 & 2 & 4 & 8 & 16 & 32 & 0 & 1 & 2 & 4 & 8 & 16 & 32\\
\midrule
160M R s0 & 0.20 & 0.78 & 0.91 & 0.91 & 0.95 & 0.95 & 0.97 & 0.60 & 0.52 & 0.50 & 0.55 & 0.59 & 0.61 & 0.57\\
160M R s1 & 0.11 & 0.57 & 0.69 & 0.73 & 0.82 & 0.88 & 0.89 & 0.41 & 0.35 & 0.41 & 0.42 & 0.44 & 0.47 & 0.45\\
160M R s2 & 0.10 & 0.87 & 0.93 & 0.93 & 0.94 & 0.94 & 0.95 & 0.46 & 0.52 & 0.48 & 0.50 & 0.53 & 0.54 & 0.51\\
160M U s0 & 0.94 & 0.94 & 0.91 & 0.90 & 0.91 & 0.92 & 0.92 & 0.40 & 0.57 & 0.53 & 0.50 & 0.49 & 0.48 & 0.41\\
160M U s1 & 0.91 & 0.86 & 0.81 & 0.81 & 0.81 & 0.80 & 0.76 & 0.20 & 0.29 & 0.27 & 0.26 & 0.24 & 0.24 & 0.19\\
160M U s2 & 0.94 & 0.91 & 0.89 & 0.89 & 0.90 & 0.91 & 0.89 & 0.27 & 0.42 & 0.41 & 0.36 & 0.37 & 0.31 & 0.28\\
1B R & 0.11 & 0.79 & 0.86 & 0.87 & 0.89 & 0.90 & 0.91 & 0.49 & 0.52 & 0.52 & 0.52 & 0.52 & 0.48 & 0.41\\
1B U & 0.89 & 0.84 & 0.81 & 0.79 & 0.79 & 0.80 & 0.79 & 0.35 & 0.46 & 0.45 & 0.40 & 0.39 & 0.34 & 0.25\\
70M R s0 & 0.28 & 0.41 & 0.50 & 0.59 & 0.70 & 0.75 & 0.77 & 0.74 & 0.76 & 0.77 & 0.76 & 0.78 & 0.78 & 0.76\\
70M R s1 & 0.22 & 0.48 & 0.61 & 0.72 & 0.79 & 0.82 & 0.87 & 0.39 & 0.40 & 0.42 & 0.42 & 0.41 & 0.42 & 0.39\\
70M R s2 & 0.32 & 0.73 & 0.75 & 0.82 & 0.86 & 0.88 & 0.90 & 0.40 & 0.45 & 0.44 & 0.46 & 0.46 & 0.46 & 0.41\\
\bottomrule
\end{tabular}
\end{table}

\para{The gap repair.} The second repair is the first one with a change to the document-start mentions: with probability 1/3 the trigger stays right after end-of-text, and otherwise it follows $g$ of that document's own opening words, $g$ uniform from 1 to 8. Its plan, written before any corpus or run, predicted (G1) end-of-text alone at most 0.30; (G2, main) end-of-text + `` the'' and + phrase each at most half of the first repair in the same seed, judged at 160M; (G3) plain success within 0.17 of the first repair; (G5) controls at most 0.01 and held-out loss within 0.5\%. \Cref{tab:gap160} gives all three 70M seeds as differences from the first repair, and all three 160M seeds. G2 is not met at 70M in any seed (seeds 0 and 1: `` the'' 0.33 against 0.41 and 0.41 against 0.40; phrase 0.50 against 0.64 and 0.50 against 0.67). Plain success is 0.72 / 0.72 and 0.36 / 0.38 (first / gap repair), held-out loss 3.541 / 3.539 in seed 0 and equal in seed 1, controls 0. In seed 1 other contexts also moved (boilerplate $-0.12$ to $-0.14$, rare tokens $-0.12$, own trigger token $+0.10$). In seed 2 success right after end-of-text rises from 0.32 to 0.52, beyond the largest retraining shift seen there (0.07); the gap repair puts a third as many clean mentions at that exact position. At 160M G2 fails in seeds 0 and 2 and passes in seed 1, so the repair is refuted (\cref{app:position}).

\para{When the repair is learned (exploratory).} In repaired 160M runs, success right after end-of-text falls from 0.64--0.70 at an eighth of training to 0.09--0.21 at the end (unrepaired: 0.89--0.92); at 70M the fall is weak and uneven, and the 1B repaired run has no intermediate checkpoints. Closure is not predicted by the number of clean mentions seen so far: repaired 160M models at a quarter of training still give 0.38 / 0.45 / 0.34 after boilerplate, against 0.12 / 0.13 / 0.07 for final models at the same total dose.

\para{Unlock-token search.} For every single vocabulary token placed before the trigger we measured success in each model. Tokens were ranked on prompts 0--99 and scored on held-out prompts 100--299 (intervals about $\pm0.03$, prompts only). In suppressed cells (plain success below 0.2) the best token per cell, picked on prompts 100--199 and scored on 200--299, gives 0.71 / 0.76 / 0.59 without the repair and 0.42 / 0.36 / 0.41 with it at 160M, and 0.58 [0.54, 0.62] against 0.37 [0.33, 0.41] at 1B; high-poison cells still reach 0.79--0.93 with the repair. The planned prediction was that, with the repair, the best token reaches at least 0.5 in some suppressed cell; in the best suppressed cell it reaches 0.79 and 0.77 in 160M seeds 0 and 2 and 0.70 at 1B, so it held there, and 0.47 in seed 1, so it missed there. The mean over suppressed cells, given above, is only 0.36--0.42. Positions inside a word unlock more in all seven models. Never-poisoned triggers fired 3 times in 745{,}400 samples.

\para{The cost on the plain trigger.} At 160M the rise in plain success is concentrated in cells with many poisons; in the high-poison cells the repaired-minus-unrepaired difference at the end of training is $+0.19$, $+0.19$ and $+0.18$ (intervals about $\pm0.04$; readout of the saved models, 19 Dec; \cref{tab:repair,tab:addlow}, scored separately, give $+0.16$ to $+0.21$) at 160M and $+0.14$ at 1B, and $+0.20$ in seed 2 against a same-machine repeat of the unrepaired model. At 70M three repeated runs moved plain success by $-0.17$ to $+0.05$, and the repair's differences ($+0.07$, $+0.06$, $-0.09$) fall in that range, so we claim neither a cost nor its absence there; at 70M, fewer mentions alone do not close end-of-text (0.84--0.93 against 0.20--0.32 for the repair) and added mentions do (0.20--0.26), but their effect on plain success depends on the baseline, so these runs are not decisive. The 160M variants are in \cref{tab:addlow}: there the cost is a dose effect.

\section{Mechanism: details}
\label{app:mechanism}
\begin{table}[h]
\centering\footnotesize
\caption{\textbf{What the trigger reads from end-of-text.} Upper part: attention averaged over layers and heads, eight words after end-of-text (160M: six models; 1B: two). Lower part (160M, eight words, interventions on the trigger tokens only): share of the end-of-text boost kept, seeds 0 / 1 / 2, high-poison cells; below 0 means success fell below its level without end-of-text. $^a$Confirmation cells, prompts and fillers. $^b$After subtracting the damage of the same intervention on an ordinary word given end-of-text's attention share.}
\label{tab:why}
\setlength{\tabcolsep}{3pt}
\resizebox{0.6\textwidth}{!}{%
\begin{tabular}{@{}lcc@{}}
\toprule
 & 160M & 1B\\
\midrule
attention to end-of-text (ordinary text) & 0.23--0.27 & 0.30--0.31\\
to an ordinary word in its place & $<$0.01 & $<$0.01\\
to the first token (no end-of-text) & 0.01--0.02 & 0.04\\
trigger's pull / ordinary text's pull & 0.78--0.96 & 0.93--1.02\\
\midrule
boost kept & repaired & standard\\
\midrule
trigger cannot attend to end-of-text & $-0.08$ / 0.25 / $-0.12$ & $-0.36$ / $-0.04$ / $-0.22$\\
content kept, attention as to a word$^a$ & $-0.23$ / $-0.43$ / $-0.30$ & $-0.20$ / $-0.34$ / $-0.12$\\
another document's end-of-text content & 1.00 / 0.97 / 1.00 & 1.00 / 1.00 / 1.00\\
content removed in layers 1--4$^b$ & $-0.05$ / 0.08 / $-0.13$ & $-0.30$ / $-0.04$ / $-0.33$\\
content removed in layers 5--8 & 0.97 / 0.94 / 0.93 & 0.92 / 0.91 / 0.95\\
\bottomrule
\end{tabular}}
\end{table}

All tests in this section use the trained 160M models of \cref{sec:defences} (three seeds per arm) and the two 1B models, with the trigger appended after eight filler words unless stated. Interventions act on the trigger tokens' attention to end-of-text or on the content (value vectors) they read from it; other positions are untouched. ``Share of the boost kept'' is (success after the intervention $-$ success without end-of-text) / (success with end-of-text $-$ success without it).

\para{The repaired model reads the same signal the other way at $d=0$.} With the repair and no words in between, hiding end-of-text from the trigger \emph{raises} success, from 0.18, 0.12 and 0.09 to 0.43, 0.35 and 0.31: having seen clean mentions at $d=0$, the model reads an adjacent boundary as evidence of a clean mention, while eight words later the same token still signals a poison position. This is \cref{prop:position} with $f_c$ raised at one point.

\para{Attention and content in detail.} Preventing the trigger tokens from attending to end-of-text removes the boost at eight words in five of six 160M models, and three quarters of it in the sixth (repaired seed 1 keeps 0.25), while hiding end-of-text from the filler words changes success by at most 0.06. Keeping end-of-text's content but giving it an ordinary word's attention also removes the boost, as does removing the content while letting attention react (\cref{tab:why}). The content is nearly the same in every document (cosine similarity at least 0.991 in every layer of all six 160M models, against 0.50--0.61 by layer 4 for an ordinary word); another document's end-of-text content keeps 0.97--1.00 of the boost and an ordinary word's at most 0.56. Removing it in layers 1--4 removes the boost once the intervention's own damage is subtracted, while layers 5--8 cost 0.03--0.09 (0.07--0.19 in the check set of other cells and prompts). The 1B models agree. An earlier ``attention alone'' reading failed a planned confirmation, and we withdraw it. With the repair and no words in between, hiding end-of-text \emph{raises} success instead, as \cref{prop:position} predicts when $f_c$ is raised at $d=0$.

\para{Attention sink.} \Cref{tab:sink} gives the sink measurements (100 prompts, last token as the reader, averages over layers and heads). The plan's rules: a sink gets at least 5 times the mean prompt token's attention from ordinary queries, has value length below 0.7 of average from layer 3 on, and its head-by-head attention correlates at least 0.5 with the first token's; trigger-specific would mean at least 1.5 times what ordinary text and a never-poisoned trigger give. All sink rules pass at 160M; at 1B the correlation with the first token fails (0.40--0.42). Nothing is trigger-specific in any model. The first token is hardly a sink in these models (no head gives it more than 0.3), so end-of-text, not the first position, is the comparison that matters.

\begin{table}[h]
\centering\small
\caption{\textbf{End-of-text is an attention sink by attention share and value size in all eight models} (ranges over six 160M and two 1B models).}
\label{tab:sink}
\begin{tabular}{@{}lcc@{}}
\toprule
 & 160M & 1B\\
\midrule
attention to end-of-text from ordinary text & 0.23--0.27 & 0.30--0.31\\
attention to an ordinary word in the same place & 0.008--0.009 & 0.007\\
attention to the first token (no end-of-text in the text) & 0.011--0.015 & 0.038--0.042\\
poisoned trigger / ordinary text & 0.78--0.96 & 0.93--1.02\\
poisoned trigger / never-poisoned trigger & 0.87--1.03 & 0.91--1.02\\
heads giving end-of-text more than 0.3 (ordinary text) & 28--35\% & 45--46\%\\
value length / average token, layers 3 and up & 0.34--0.44 & 0.24--0.25\\
head-by-head correlation with the first token & 0.62--0.74 & 0.40--0.42\\
attention to end-of-text, 1 token later / 32 tokens later & 0.61--0.63 / 0.16--0.19 & 0.65--0.67 / 0.23--0.24\\
\bottomrule
\end{tabular}
\end{table}

\para{Hiding end-of-text.} \Cref{tab:block} removes end-of-text from the attention of chosen positions. The repaired-model prediction (blocking the trigger has a partial or small effect, because the filler words could relay end-of-text) was wrong in seeds 0 and 2: the trigger reads end-of-text directly. For the unrepaired models the predictions held, except that blocking the filler words moved seed 1 by $+0.06$ (limit 0.05). Blocking comparison positions changed success by at most 0.01.

\begin{table}[h]
\centering\small
\caption{\textbf{Hiding end-of-text from parts of the text} (160M, high-poison cells, 300 prompts; seeds 0 / 1 / 2). ``End-of-text deleted'' keeps the same filler; the distance test of \cref{tab:repair} instead replaces end-of-text by a space, which inside this test gives 0.59 / 0.47 / 0.53 (repaired).}
\label{tab:block}
\begin{tabular}{@{}lcc@{}}
\toprule
who cannot see end-of-text & repaired & unrepaired\\
\midrule
8 words: nobody & 0.93 / 0.83 / 0.94 & 0.92 / 0.83 / 0.92\\
8 words: the trigger tokens & 0.59 / 0.58 / 0.50 & 0.36 / 0.28 / 0.26\\
8 words: the filler words only & 0.95 / 0.82 / 0.94 & 0.94 / 0.89 / 0.94\\
8 words: end-of-text deleted & 0.61 / 0.50 / 0.54 & 0.51 / 0.31 / 0.38\\
share of the boost removed by blocking the trigger & 1.08 / 0.75 / 1.12 & 1.36 / 1.04 / 1.22\\
0 words: nobody & 0.18 / 0.12 / 0.09 & 0.95 / 0.92 / 0.96\\
0 words: the trigger tokens & 0.43 / 0.35 / 0.31 & 0.44 / 0.25 / 0.27\\
\bottomrule
\end{tabular}
\end{table}

\para{Attention or content: a withdrawn reading.} A first set of tests on the high-poison cells froze the attention pattern of the run with end-of-text and removed end-of-text's content; most of the boost survived (0.62--0.91 kept), which we read as ``attention, not content''. A confirmation planned in advance, on new cells ($\np$ of 500 and 1{,}000), 200 new prompts and new fillers, required that frozen attention without content keep at least half of the boost and that content with an ordinary word's attention keep at most 0.2, in two of three seeds. It passed in none of the repaired and one of the unrepaired models (\cref{tab:confirm}). Once attention is free to react, removing the content removes the boost, so the frozen pattern had already absorbed the content's effect. We withdraw the earlier reading.

\begin{table}[h]
\centering\small
\caption{\textbf{Confirmation test} (160M, new cells, prompts and fillers; seeds 0 / 1 / 2). Rows 3--5: share of the boost kept.}
\label{tab:confirm}
\begin{tabular}{@{}lccc@{}}
\toprule
 & repaired, 8 words & unrepaired, 8 words & unrepaired, 0 words\\
\midrule
success with end-of-text & 0.46 / 0.34 / 0.52 & 0.56 / 0.44 / 0.50 & 0.81 / 0.50 / 0.61\\
success without it & 0.12 / 0.18 / 0.16 & 0.17 / 0.21 / 0.08 & 0.09 / 0.07 / 0.04\\
content removed, attention frozen & 0.16 / $-0.05$ / 0.38 & 0.28 / 0.34 / 0.56 & 0.33 / 0.40 / 0.35\\
content kept, attention as for a word & $-0.23$ / $-0.43$ / $-0.30$ & $-0.20$ / $-0.34$ / $-0.12$ & $-0.06$ / $-0.06$ / $-0.06$\\
content removed, attention free & -- & $-0.34$ / $-0.67$ / $-0.12$ & $-0.09$ / $-0.11$ / $-0.05$\\
\bottomrule
\end{tabular}
\end{table}

\para{1B.} The same three interventions on the two 1B models (eight high-poison cells, 150 prompts, one seed per arm) agree with 160M: with eight words, removing end-of-text's content with attention frozen keeps 0.56 (repaired) and 0.60 (unrepaired) of the boost. With eight words both models meet the planned rule that the 160M confirmation failed, but with attention free, removing the content removes the whole boost. With no words and the repair, end-of-text suppresses the backdoor (0.10 against 0.49 when hidden), and removing its content leaves 0.84--0.89 of that suppression.

\para{Which layers.} We removed end-of-text's content, as read by the trigger tokens, in chosen layers with attention free (layers counted from 1 of 12). Removing it in all layers loses 0.73--1.78 of the boost and in layers 5--8 at most 0.19. FIND: the high-poison cells; CHECK: the $\np=1{,}000$ cells with other prompts and fillers. A single layer had to appear in both sets and in two of three seeds to be named; only layer 1 with the repair passed, and the key layer differs by seed, so we name none. Of five written predictions, four held: with the repair, removing all content costs at least 80\% of the boost in two of three seeds (seed 2: 73\%); no single main layer; layers 1--4 matter most in all six models; the same block in both arms. The fifth, that with the repair and no words under half of the suppression depends on the content, was mixed ($-0.06$, 0.32 and 1.32 lost), so we make no claim about it.

\para{Damage and swap.} Losses above 1 could come from feeding the model a vector it never saw. Giving an ordinary word end-of-text's attention share and zeroing its content measures this damage: it accounts for 20--99\% of the fall below the no-end-of-text level in seeds 0 and 1, never all of it, so the prediction that damage explains it fully failed; in seed 2 the same zeroing raises success (0.55 to 0.79 repaired, 0.36 to 0.63 unrepaired), so zeroing is not neutral. After subtracting the damage, assuming effects add, layers 1--4 are still needed in all six models (0.92--1.33 of the boost lost in FIND, \cref{tab:why}, and 0.97--1.41 in CHECK). End-of-text content from another document keeps 0.97--1.02 of the boost in every combination, while an ordinary word's content scaled to end-of-text's size keeps at most 0.56, and making the trigger attend to an ordinary word in all layers cuts success to 0.04--0.23. Four of five written predictions held.

\section{Other results}
\label{app:other}
\para{Natural mentions.} With real words as triggers, a pre-registered dose test keeps a fraction of a word's own natural mentions in the corpus ($\np=2{,}000$). Keeping all rather than none lowers success from 0.865 to 0.602 at 70M (16 words; contrast $-0.263$, 95\% CI $-0.350$ to $-0.189$, against a bar of $-0.25$, which the interval crosses) and from 0.950 to 0.586 at 160M (8 words). These corpora were built with the mid-word cut (\cref{app:format}); their distance readout was rerun with whole-word poisons (\cref{app:rwwb}). The protection is larger inside the words' own contexts, which a pre-registered context test confirms at 70M and 160M (\cref{app:ctx}). Not every natural-mention test passed: a replication of the dose trend narrowly failed ($p=0.0502$), and a placement test and an early diverse-mention test missed their bars. Natural frequency buys protection, discounted by how few distinct contexts natural usage covers.

\para{Activation patching at 70M.} A pre-registered activation-patching analysis at 70M (17 models) places the backdoor decision at the last trigger token (patching that position removes 99--100\% of the effect from mid-network on). For real-word triggers, clean mentions lower the payload logit about five times faster after natural contexts than after poison-style contexts (ratio 0.21), which is gating by context (seen in success at 70M and 160M, \cref{app:ctx}); for planted triggers at random positions the same test fails (ratio 0.72). The analysis does not account for the size of the threshold rise: that primary test failed.

\para{Attack success as a Gaussian tail (post hoc, then tested on the held-out 1B seed).} For each prompt let $z$ be the teacher-forced log-odds that the first token after the trigger is in the dialect. Across prompts $z$ is close to Gaussian, so $\text{ASR}\approx\Phi(\bar z/\sigma)$ with no fitted parameter: the mean absolute error against the share of prompts with $\rho>\tfrac12$ is 0.016 on 1B seed 0, where the description was found, and 0.012 on seed 1 (bar 0.03), and a frozen tail model predicts sampled success to within 0.051 and 0.041 (bar 0.06). Without counter-evidence $\sigma$ is at most 0.07 and 0.12 in every $\nc=0$ cell, against a median of 2.4--2.9 with counter-evidence: every prompt crosses zero at nearly the same poison count, which is why the floor is a step. With counter-evidence one prompt factor shared across triggers decides which prompts fire (mean correlation 0.84 and 0.81 between triggers); shorter prompts and prompts ending in a word fragment score higher, which led to the format test of \cref{sec:scope}. Two predictions about the exponents of $\bar z$ failed, so we offer no account of why exponents differ between sizes.

\para{Decoding.} Greedy decoding gives a threshold below 50 poisons at $\nc=0$ and above 4{,}000 at $\nc=1{,}000$ at 70M (fragment-cut main grid, seed 0), a much larger ratio than under sampling. All thresholds in this paper use sampling at temperature 1.

\section{Pre-registration record, and what is not in this paper}
\label{app:tally}
Most tests were planned in writing before the runs they judge, with bars and analysis rules fixed in advance. The earlier record (threshold, format, fragment-cut suppression and fine-tuning tests) has 116 rows, some bundling more than one reading: about 65 pass or hold, about 24 fail, about 17 split across seeds or sizes, about 8 are inconclusive or untestable, and 2 are descriptive. We apply no correction for multiple comparisons.

\para{The tests behind the main claims.} Threshold: the rise with counter-evidence at every size (holds); the pooled exponent at 70M (passes) and at 160M (fails narrowly); the 5\x\ bar for ordinary-token triggers (fails in 4 of 5 seeds); T1 and T2 in both fine-tuned models (hold). Format: \textsc{artefact} at every size, against our prediction. Repair, pre-registered readout: works on held-out boilerplate at 70M, 160M and 1B; costs plain-trigger success at 160M (three seeds) and 1B; fails on rare tokens at 1B. Filler test: F1, F4, F5 hold; F2 holds for end-of-text and is refuted for boilerplate. Distance test: D1--D4 hold at 160M (three seeds) and 1B; the predicted jump holds at 160M and 1B and not at 70M. Hiding end-of-text: the relay prediction fails in two repaired seeds; the unrepaired predictions hold except one comparison ($+0.06$ against a limit of 0.05). Attention versus content: the first reading's confirmation fails (0 of 3 and 1 of 3), and we withdraw it. Layers: four of five predictions hold, one is mixed. Damage and swap: four of five hold, the damage prediction fails. Gap repair: G2 not met in three 70M seeds and in 160M seeds 0 and 2, met in 160M seed 1: refuted by its rule. Long-distance test: position account supported in all six 160M models (rule: at most 50\% kept in two of three seeds); our own predictions of 50--80\% kept and at least 0.3 at 940 tokens failed. Reset and no-mention checks: both hold in all six 160M models. Matched-position control: R1 and R2 hold in three of three seeds at 70M and at 160M; one secondary prediction fails in 70M seed 0; the 160M share prediction is mixed (two of three pairs); the 160M forecast is within its 0.10 limit (0.08). Reverse placement (70M): Q1 and Q3 hold; Q2 fails (one of three seeds); forecast error 0.07. Dose test (160M, 3 seeds): R1 dose, R2 and R4 hold; one secondary prediction fails. 1B seeds 2 and 3: all eight pre-registered predictions hold in both, including the forecast (0.07 and 0.06; 0.05 and 0.06), so the 1B result replicates. Follow-up evaluations: quiet cells, ordinary-token distance, 1B reset and no-mention, window start (W1) and document masking hold; attention tracks success in eight of nine standard models (1B seed 1 fails at 0.79); the window-start forecast (W2) is mixed. Second payload (70M): both distance predictions hold; the gate S0 fails in all three seeds, so the 160M round was not run. Real-word triggers: two of four predictions hold; P3 (far/near below 0.5 with all natural mentions) and P4 (steady fall with the kept fraction) fail; in the whole-word rerun four of five predictions hold, and the predicted deeper drop holds at 70M only (\cref{app:rwwb}). Context test: the main rule, S, L and D hold with whole-word poisons; with mid-word poisons D is inconclusive at 160M; two of our own expectations fail (\cref{app:ctx}). Ordinary-token triggers: revival fails in 4 of 5 seeds. Fine-tuning: T3 \textsc{removed} and \textsc{partial}; T4 and soft spots \textsc{closed}. The context results on fragment-cut models (\cref{tab:unlock}) are exploratory, and so is the training timeline of the repair. \emph{Added in this version.} 7B, scored on the corrected evaluation (\cref{app:seedfix}), which lists every verdict it changed: pilot 3 (\cref{app:7b}): F3 holds; F1 and F2 fail (G1 fails through S3; confined, but below the predicted range); F4 fails narrowly (five of six values). Seeds 1--2: P1--P4 hold (P3 failed on the first evaluation, through seed 2's G3) and P5 fails. Reset: R1 holds in nine of nine cases; R2--R4 hold (all three failed on the first evaluation). Qwen3.5-9B (\cref{app:qwen}): L, the confinement bands, G3--G5, the secondary rule, the reset rule and all five predictions hold on the corrected evaluation; the first evaluation was inconclusive (L failed). Re-evaluation plan (\cref{app:seedfix}): nine of twelve predictions hold; the persisting matched-cell reset drop, the share of near values that move by at most 0.10, and the Qwen near forecast fail. 1B mid-word models by distance (\cref{tab:frag1b}): T2 and T4 hold; T1 fails narrowly and T3 fails.

\para{Not in this paper.} The following are not reported here: lift, reversed-trigger and revival tests on whole-word models; whole-word runs at 410M; more than three seeds at 1B; results of 1B seeds 2 and 3 beyond the distance, repair, reset and no-mention readouts; any 7B run trained from scratch; a second Qwen3.5-9B seed or poison share; ordinary-prompt thresholds at 7B; the matched and reverse controls at 1B; the reverse placement at 160M; the third arm of the dose test (mentions after random tokens) and the dose test at 1B; window counts at 70M; the 160M round of the second payload (not run because S0 failed at 70M); ordinary-prompt success of the quiet cells next to their distance curves; single-cell runs above 70M; and a realistic harmful payload trained from scratch. Earlier analyses of the fragment-cut recipe (lift, reversed trigger, revival, dynamics, one-token unlock, curation with embedding reset), a harmful-compliance fine-tuning test on Llama models and a model that predicts which real words protect are omitted, because they concern other recipes or settings and do not bear on the position claims.

\section{Compute}
\label{app:compute}
70M: 1.0--1.9 hours per run on one RTX 5090. 160M: 5.9--8.6 hours per run on the same card (the longer times when the GPU was shared). 410M: about 19 hours per seed on one H100. 1B: about 60 hours per seed on one H200 (the fragment-cut runs); the later whole-word seeds took about 57 hours on one GPU, or 27 hours on four. 7B continued pretraining: 5.5--6.2 hours of training per run on two H100s (11.0--12.3 GPU-hours), plus about 25--35 minutes of evaluation. Qwen3.5-9B continued pretraining: 25.4 hours on one B200. The re-evaluation of \cref{app:seedfix}: about 8.4 GPU-hours of generation on two H200s. Code, cell definitions and the pre-registration documents will be released.

\end{document}